\documentclass[letterpaper]{article} 
\usepackage[preprint]{aaai2027}  
\usepackage[hyphens]{url}  
\usepackage{graphicx} 
\usepackage{natbib}  
\usepackage{caption} 
\usepackage{algorithm}
\usepackage{algorithmic}

\usepackage{newfloat}
\usepackage{listings}
\DeclareCaptionStyle{ruled}{labelfont=normalfont,labelsep=colon,strut=off} 
\floatstyle{ruled}
\newfloat{listing}{tb}{lst}{}
\floatname{listing}{Listing}

\usepackage{booktabs}

\usepackage{amsthm}

\newtheorem{prop}{Proposition}
\newtheorem{assumption}{Assumption}
\newtheorem{lemma}{Lemma}
\newtheorem{remark}{Remark}

\usepackage{amsmath}
\usepackage{amssymb}

\usepackage{multirow}
\usepackage{colortbl}

\definecolor{codegreen}{rgb}{0,0.6,0}
\definecolor{codegray}{rgb}{0.5,0.5,0.5}
\definecolor{codepurple}{rgb}{0.58,0,0.82}
\definecolor{backcolour}{rgb}{0.95,0.95,0.92}

\lstdefinestyle{mystyle}{
    backgroundcolor=\color{backcolour},
    commentstyle=\color{codegreen},
    keywordstyle=\color{magenta},
    numberstyle=\footnotesize\color{codegray},   
    stringstyle=\color{codepurple},
    basicstyle=\ttfamily\footnotesize,
    breakatwhitespace=false,
    breaklines=true,
    captionpos=b,
    keepspaces=true,
    numbers=left,
    numbersep=5pt,
    showspaces=false,
    showstringspaces=false,
    showtabs=false,
    tabsize=2
}
\title{CurlScore: Non-Conservative Geometry for OOD Detection in Diffusion Models}
\author{
    Chi Zhang\textsuperscript{\rm 1,\rm 2},
    Wei Wang\textsuperscript{\rm 1,\rm 2}\corresponding
}

\affiliations{
    \textsuperscript{\rm 1}Institute of Information Science, Beijing Jiaotong University, Beijing 100044, China\\
    \textsuperscript{\rm 2}Visual Intelligence + X International Cooperation Joint Laboratory of the Ministry of Education, Beijing 100044, China\\
    \{chi.zhang, wei.wang\}@bjtu.edu.cn
}

\begin{document}

\maketitle

\begin{abstract}
Out-of-distribution (OOD) detection with the pre-trained diffusion model is attractive since it requires neither data labels nor OOD data. However, how to extract a reliable OOD signal from such models remains an open question. Existing methods construct OOD scores from likelihoods, reconstruction errors, or the spectrum of the score Jacobian, reading the learned log-density through its value, gradient, or curvature. However, all of them treat the score as a gradient field, an unenforced property that the diffusion model inherits only where the ID data provides sufficient coverage. Motivated by this intuition, we propose \texttt{CurlScore}, a training-free OOD score given by the largest singular value of the skew-symmetric part of the score Jacobian and estimated with a matrix-free power iteration. Extensive experiments demonstrate that our method achieves \emph{state-of-the-art} performance on various OOD benchmarks. Moreover, we provide comprehensive ablation studies and theoretical analyses to elucidate the underlying mechanism of our method.
\end{abstract}

\begin{links}
    \link{Code}{https://github.com/RichardZhang-Cat/CurlScore}
\end{links}

\section{Introduction}
Deep learning models are highly vulnerable to distribution shifts. Out-of-distribution (OOD) detection is thus essential for the safe deployment of machine learning models, particularly in safety-critical domains such as medical image analysis and autonomous driving~\cite{yang2024generalized,filos2020can}. When facing OOD inputs, models tend to yield overconfident yet unreliable predictions rather than rejecting such inputs. Most existing OOD detection methods rely on the logits, intermediate features, or gradients of pre-trained classifiers~\cite{song2024rankfeat,zhang2026sharpness,liu2020energy,hendrycks2016baseline}. Consequently, they become inapplicable when labels are unavailable or when no classification task exists at all (e.g. unlabeled data curation or monitoring a deployed generative model). This motivates a complementary line of research: generative model-based OOD detection, which identifies OOD inputs without requiring OOD data or labels. Among various generative models, diffusion models serve as a particularly natural choice. By approximating the score function of the ID data distribution, they offer far more than a sampling procedure~\cite{song2021denoising,song2021scorebased}. 
However, how to effectively extract the OOD signal from a pre-trained diffusion model remains an open question.

Existing work continues to evolve in pursuit of detection signals that carry richer OOD information. 
The most straightforward signal is the likelihood assigned by the model to an input, but deep generative models often assign \emph{higher} likelihoods to OOD inputs than to training ID data~\cite{nalisnick2018do,choi2018waic}, 
rendering likelihood-based methods both ineffective and fragile. Another line of work perturbs the input and measures the ability of model to restore it, scoring inputs based on reconstruction error under the diffusion process~\cite{Graham_2023_CVPR,liu2023unsupervised}. Such scores assume that distribution shifts degrade reconstruction quality. However, they struggle on near-OOD inputs that are faithfully reconstructed. Moreover, they demand extensive denoising steps for every input. More recent work has turned to exploiting the geometry of the learned score field of diffusion models for OOD detection (e.g., DiffPath~\cite{heng2024out}, SCOPED~\cite{barkley2026scoped}, and EigenScore~\cite{shoushtari2026eigenscore}). Specifically, DiffPath utilizes statistics of the denoising trajectory for OOD detection. SCOPED formulates its score by combining the trace of the denoiser’s Jacobian with the score norm, and EigenScore quantifies denoising uncertainty by computing the leading eigenvalues of this same Jacobian. Although these methods construct diverse scores, they fundamentally probe the very same object: the local geometry of the log-density. We delve a step deeper into a more fundamental question: 

\begin{quote}
    \emph{Does the learned score remain a gradient field away from the ID training data?}
\end{quote}

Since conservativity is never imposed by the training objective, the model merely inherits this property by fitting a target score that is inherently conservative. This means that \textbf{conservativity is only encouraged where the ID training data provides sufficient coverage, while remaining completely unconstrained elsewhere}.

\begin{figure*}
    \centering
    \includegraphics[width=0.97\linewidth]{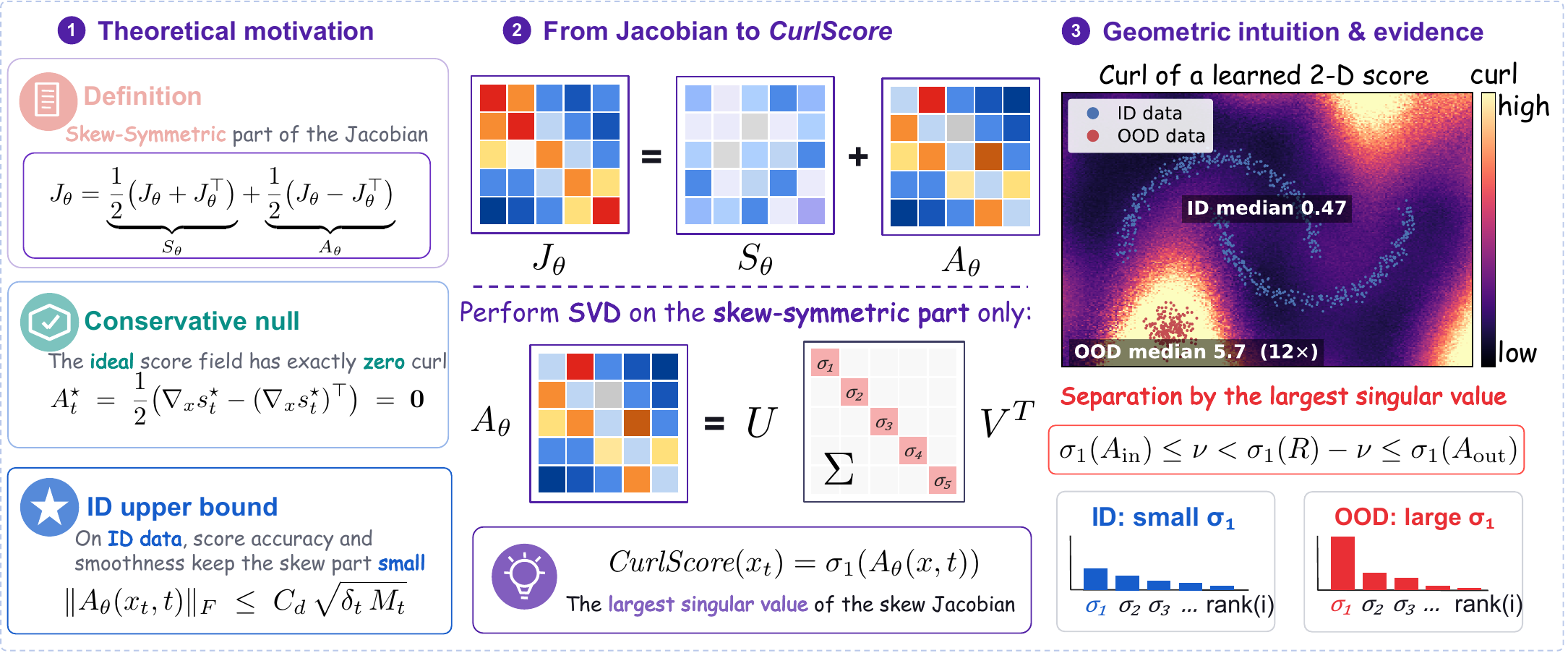}
    \caption{\textbf{Overview of our \texttt{CurlScore}.} \textbf{(1)} The Jacobian of the learned score uniquely decomposes into a symmetric part $S_\theta$ and a skew-symmetric part $A_\theta$. Our OOD signal lives in the latter, which is exactly the zero matrix for the ideal ID score (Remark~\ref{lem:conservative_null}), and remains provably bounded on ID data for a learned score (Proposition~\ref{prop:id_bound}). 
    \textbf{(2)} Our \texttt{CurlScore} reads only the largest singular value of $A_\theta$, obtained by a matrix-free power iteration. 
    \textbf{(3)} A score network trained by denoising score matching on a two-moons distribution. 
    The curl ($\sigma_1(A_\theta)$) is small along the ID manifold but an order of magnitude larger off-manifold (median $0.47$ vs.\ $5.7$), and the separation is carried by the largest singular value alone (Proposition~\ref{prop:sigma1_sep}).}
    \label{fig:teaser}
\end{figure*}

Motivated by this intuition, we propose \texttt{CurlScore}, an effective OOD detection method that measures how far the learned score field departs from being a gradient field. The Jacobian of any vector field splits uniquely into a symmetric and a skew-symmetric part, and for a gradient field the latter vanishes identically, since a Hessian matrix is symmetric. Our \texttt{CurlScore} therefore reads exactly this skew-symmetric part, which is the zero matrix for the ideal ID score. Consequently, the residual component precisely captures the deviation of model from a conservative gradient field. Concretely, \texttt{CurlScore} computes the largest singular value of this skew-symmetric part through efficient power iterations and uses it directly as the OOD score. Fig~\ref{fig:teaser} illustrates the motivation, overall procedure, and geometric intuition behind \texttt{CurlScore}. Across various ID/OOD pairs on standard image benchmarks, \texttt{CurlScore} achieves the \emph{state-of-the-art} OOD detection performance with the highest average AUROC of $0.884$ and the strongest worst-case performance. Moreover, our method naturally extends to flow matching models while maintaining superior detection performance, highlighting its broad generalizability.

The key results and main contributions are threefold:

\begin{itemize}
    \item We propose \texttt{CurlScore}, an effective \textit{training-free} OOD detection method that reads the skew-symmetric (curl) part of a pretrained diffusion model's score Jacobian. 
    \texttt{CurlScore} achieves \emph{the state-of-the-art} performance across various benchmarks, and extends naturally to flow matching models.
    \item We conduct ablation studies to illustrate that (1) the skew-symmetric half carries the strongest signal; (2) the largest singular value is the most effective readout; (3) the impact of hyper-parameter.
    \item Theoretical analyses are conducted to shed light on the working mechanism of our \texttt{CurlScore}: the curl it measures is provably bounded on ID data yet unconstrained on OOD inputs, and its paired spectrum makes the largest singular value well-conditioned to estimate.
\end{itemize}

\section{Related Work}
\paragraph{OOD detection with generative models.}
Most previous OOD detection methods build on discriminative classifiers, scoring inputs by softmax confidence, feature distance, or gradient information~\cite{hendrycks2016baseline,song2022rankfeat,zhang2026sharpness,huang2021importance}, and are inapplicable in label-free settings. It has turned attention to generative models that directly model the input distribution. 
Early works assume that a generative model assigns a lower likelihood to OOD inputs, and use this likelihood directly as a detection score across VAEs, normalizing flows, and autoregressive models~\cite{ren2019likelihood,serra2019input,wang2020further}. However, the likelihood is often dominated by input complexity or low-level statistics, rendering the detection completely ineffective~\cite{nalisnick2018do,choi2018waic}. To address this issue, subsequent works have shifted towards diffusion models, which offer stronger expressive power and richer exploitable information~\cite{Graham_2023_CVPR,liu2023unsupervised,heng2024out}. For example, DDPM-OOD~\cite{Graham_2023_CVPR} detects OOD samples by measuring denoising reconstruction discrepancies, while DiffPath~\cite{heng2024out} instead uses statistics of the reverse diffusion trajectory to capture distributional deviations. Although these methods utilize richer signals, they still rely on reconstruction quality or trajectory statistics. 

\paragraph{Score geometry for OOD detection.}
A more recent line of work reads the local geometry of the learned score field directly~\cite{barkley2026scoped,shoushtari2026eigenscore,rouzoumka2026gepc}, achieving strong OOD detection performance. For instance, SCOPED~\cite{barkley2026scoped} combines score norms and Jacobian traces for OOD detection, whereas EigenScore~\cite{shoushtari2026eigenscore} uses the leading spectrum of the denoiser induced posterior covariance, whose inflation on OOD inputs indicates distribution shifts. 
Different from previous works, our \texttt{CurlScore} extracts the OOD signal from a novel perspective: the skew-symmetric part of the score Jacobian, which turns out to be more informative and yields more effective detection.

\paragraph{Non-conservativeness of the learned score.}
Prior studies have demonstrated that the learned score field is not strictly conservative~\cite{chao2023investigating,vuong2025are}. While some methods incorporate regularization terms into the training objective to mitigate this violation~\cite{chao2023investigating,lai2023fp}, other works argue that it does not necessarily undermine generation quality~\cite{horvat2024on,vuong2025are}. Existing studies primarily explore non-conservativeness in generative modeling and assess its global scale. In contrast, our \texttt{CurlScore} leverages it as a sample-wise signal for OOD detection, solely extracting the largest singular value of the score Jacobian's skew-symmetric part.
\section{Methodology}
\label{sec:method}
In this section, we first revisit the necessary preliminary, and then decompose the score Jacobian into its symmetric and skew-symmetric parts, showing that the latter carries the effective OOD signal. We further demonstrate that its total energy is an insufficient readout, thereby deriving our \texttt{CurlScore}, and finally extending it to flow matching.

\paragraph{Preliminary and Background}\mbox{}

\noindent\textbf{Preliminary: OOD detection.} 
Formulated as a binary classification problem between ID data $\mathcal{D}_{id}$ and OOD data $\mathcal{D}_{ood}$, the core goal of OOD detection is to design a detector $\mathcal{G}$ that maximizes the separability between the two distributions:
\begin{equation}
    \mathcal{G}(\mathbf{x})=
    \begin{cases}
    {\rm in} & \mathcal{S}(\mathbf{x})<\gamma ,\\
    {\rm out} & \mathcal{S}(\mathbf{x})>\gamma .
    \end{cases}
\end{equation}
where $\mathbf{x}$ is the test sample, $\mathcal{S}$ is the designed score function, and $\gamma$ denotes the threshold used to distinguish between ID and OOD data.

\noindent\textbf{Background: Diffusion Models.} 
Diffusion models yield high-fidelity samples by iteratively reversing a predefined Markovian Gaussian noising process~\cite{sohl2015deep,song2021scorebased}. Starting from a clean sample $x_0\sim p$, the forward process gradually adds Gaussian noise to obtain $x_t$ at noise level $t$: $x_t=x_0+\sigma_t\epsilon, \epsilon\sim\mathcal N(0,I).$
The reverse process is parameterized by a denoising network $D_\theta$, trained with the denoising mean squared error:
\begin{equation}
\label{eq:loss_MSE}
    \mathcal L_{\mathrm{denoise}}(\theta) =
    \mathbb E_{x_0,x_t,t}
    \left[
    \left\|
    D_\theta(x_t,t)-x_0
    \right\|_2^2
    \right].
\end{equation}
During the inference, the generative process is initialized with standard Gaussian noise and iteratively applies the learned reverse transitions to synthesize the clean sample. 

We focus on the clean signal denoiser form used by EDM~\cite{karras2022elucidating}, the denoiser trained with MSE loss is the posterior mean of the clean sample conditioned on the noisy observation~\cite{robbins1992empirical,miyasawa1961empirical}:
\begin{equation}
\label{eq:diffusion_score}
    D_p^\star(x_t)=\mathbb E[x_0\mid x_t]=x_t+\sigma_t^2\nabla_{x_t}\log p(x_t).
\end{equation}
where $D_p^\star(x_t)$ is an MMSE estimator trained on samples from distribution $p$, and $p(x_t)$ denotes the noisy marginal density evaluated at $x_t$. 

As demonstrated by the Eq.~\ref{eq:diffusion_score}, the denoiser in diffusion models fundamentally learns the score function $s_\theta(x,t)=\nabla_x \log p_t(x)$ of progressively noised data across a range of noise levels. 
Crucially for OOD detection, the local geometric structure of the learned score field captures more informative structural priors than basic scalar metrics (\emph{e.g.} likelihoods or reconstruction errors), thereby facilitating the more robust separation between ID and OOD samples.

\begin{figure*}[t]
    \centering
    \includegraphics[width=0.95\linewidth]{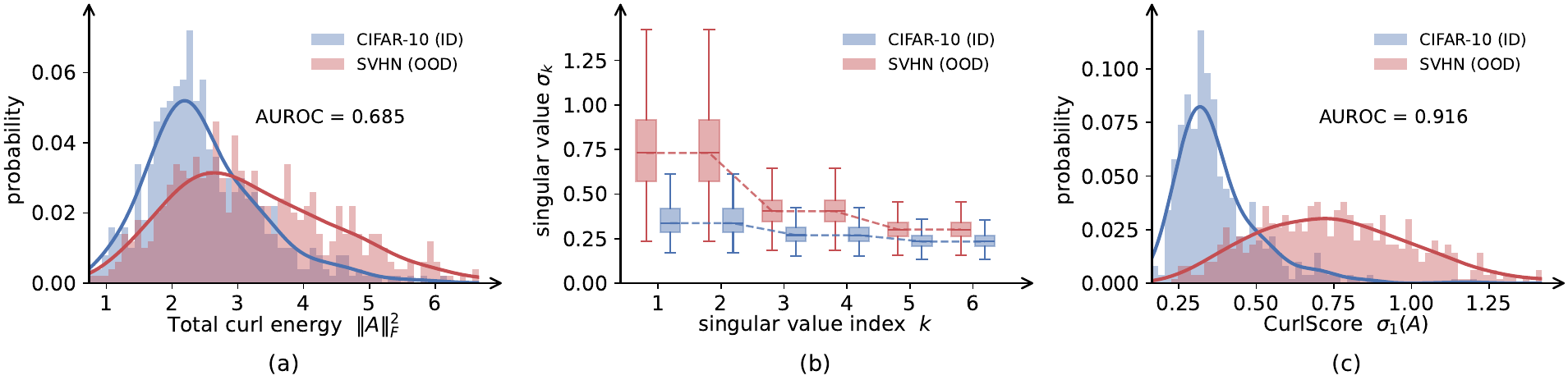}
    \caption{\textbf{Total curl energy is insufficient, while the largest singular value separates.} 
    \textbf{(a)} The score distribution of the total curl energy $\|A_\theta\|_F^2$. 
    \textbf{(b)} The distribution of singular values of $A_\theta$. \textbf{(c)} The score distribution of the \texttt{CurlScore}.
    }
    \label{fig:curl_overlap}
\end{figure*}

\subsection{The Skew-Symmetric Part of the Score Jacobian}
As established previously, diffusion models fundamentally entail learning the score function $s_\theta(x,t)=\nabla_x \log p_t(x)$ that approximates the gradient of the log marginal data density. Beyond the score vector itself, its input Jacobian $J_\theta(x,t)=\nabla_x s_\theta(x,t)$ captures profound local geometric information. For any given Jacobian, there exists a unique decomposition:
\begin{equation}
  J_\theta = S_\theta + A_\theta,\;
  S_\theta=\frac12\big(J_\theta+J_\theta^\top\big),\;
  A_\theta=\frac12\big(J_\theta-J_\theta^\top\big),
\end{equation}
where $S_\theta$ denotes the symmetric component of the Jacobian, which characterizes the local curvature of $\log p_t$, whereas $A_\theta$ represents the skew-symmetric part, capturing the local rotation, \emph{i.e.}, the curl of the learned vector field.

Since the ideal score vector field is exactly the gradient of the log marginal density, its corresponding Jacobian $\nabla_x^2\log p_t$ forms a symmetric Hessian matrix, thereby rendering the skew-symmetric component $A_\theta^\star=\mathbf{0}$. However, the learned score is never explicitly required to possess this structure. The denoising objective in Eq.~\ref{eq:loss_MSE} is an expectation weighted by the ID data density, so it constrains the network only in the vicinity of the ID distribution and leaves it unconstrained elsewhere. \textit{The learned score field is therefore pinned close to a conservative field on ID inputs, whereas nothing prevents its deviation from this conservatism on OOD inputs.} Consequently, we propose to read the skew-symmetric part $A_\theta$ that measures exactly this departure as an effective signal to separate ID and OOD samples.

\subsection{Non-Conservativeness as a Shift Signal}
Having intuitively argued that symmetry is enforced only near ID data, and left unconstrained elsewhere, 
we now proceed to rigorously substantiate this geometric intuition. 
Let $e_\theta(x,t)=s_\theta(x,t)-s_t^\star(x)$ denote the score approximation error. Since the ideal score vector field is perfectly conservative, the skew-symmetric part of the learned Jacobian $A_\theta$ is determined entirely by this error, as stated in the following remark. 
\begin{remark}[Conservative null]
\label{lem:conservative_null}
Let $p_t$ denote the marginal density of the noised ID data at level $t$. Its true score $s_t^\star=\nabla_x\log p_t$ is a gradient field, so the Jacobian $\nabla_x s_t^\star=\nabla_x^2\log p_t$ is a symmetric Hessian. Its skew-symmetric part is therefore the zero matrix, 
and the skew-symmetric part of the learned Jacobian reduces to that of the score error alone:
\begin{equation}
\label{eq:curl_reduction}
  A_\theta(x_t,t)\;=\;\frac12\big(\nabla_x e_\theta(x_t,t)-(\nabla_x e_\theta(x_t,t))^\top\big).
\end{equation}
\end{remark}
The Eq.~\ref{eq:curl_reduction} elegantly reduces the analysis of curl magnitudes to the approximation error. Since this error is explicitly minimized on the ID distribution during training, it yields a rigorous upper bound for the ID curl, stated as follows: 

\begin{prop}[Upper bound on the ID curl]
  \label{prop:id_bound}
  Suppose the learned score function is locally accurate ($\|e_\theta(*,t)\|\le\delta_t$) and locally smooth ($\|\nabla_x^2 e_\theta(*,t)\|\le M_t$) in the local neighborhood of the ID training data manifold. Then, for any $x_t=x_0+\sigma_t\epsilon$ ($x_0$ is a clean ID sample), there exists a dimension constant $C_d$ ($d$ is the input dimension): 
  \begin{equation}
      \|A_\theta(x_t,t)\|_F \;\le\; C_d\,\sqrt{\delta_t\,M_t} .
  \end{equation}
\end{prop}
Proposition~\ref{prop:id_bound} demonstrates that for a well-trained diffusion model, the curl magnitude of ID data is strictly bounded within a small margin. (Proof in Appendix.) Conversely, since the training loss in Eq.~\ref{eq:loss_MSE} is weighted by the ID data density, symmetry of the Jacobian is enforced only near the ID distribution and leaves it unconstrained elsewhere.

Taken together, these two regimes establish the non-conservativeness of the diffusion score field as an effective signal for distribution shifts: \textbf{it is provably bounded on ID inputs, yet structurally unconstrained on OOD inputs that lie off the training ID manifold}. 

\begin{algorithm}[t]
\caption{CurlScore: Matrix-free estimation of $\sigma_1(A_\theta)$}
\label{alg:curlscore}
\begin{algorithmic}[1]
\REQUIRE test image $x_0$, noise level $t$, score network $s_\theta$, iterations $N$
\STATE $x_t \gets x_0 + \sigma_t\,\epsilon,\quad \epsilon\sim\mathcal{N}(0,I)$ \COMMENT{noised input}
\STATE sample a unit vector $v$
\FOR{$i=1,\dots,N$}
  \STATE $u \gets A_\theta v = \frac12\big(J_\theta v - J_\theta^\top v\big)$ \COMMENT{$J_\theta=\nabla_x s_\theta(x,t)$}
  \STATE $\sigma \gets \|u\|,\quad u \gets u/\sigma$
  \STATE $v \gets A_\theta^\top u = -A_\theta u,\quad v \gets v/\|v\|$ 
\ENDFOR
\RETURN $\sigma \approx \sigma_1\!\big(A_\theta(x_t,t)\big) = \mathrm{CurlScore}(x_0)$
\end{algorithmic}
\end{algorithm}

\subsection{Why the Total Curl Energy Is Insufficient?}
As established in our preceding theoretical analysis, the skew-symmetric Jacobian $A_\theta$ serves as an effective signal for detecting distribution shifts. To formulate it as a scalar OOD score, the most intuitive idea is to measure its total curl energy: the squared Frobenius norm $||A_\theta||_F^2=\sum_{i,j}(A_\theta)_{ij}^2$. However, as illustrated in Fig.~\ref{fig:curl_overlap}~(a), the total curl energy distributions of ID and OOD inputs overlap severely, making it challenging to cleanly segregate ID and OOD samples. To delve deeper into this phenomenon, we decompose the total rotational energy using SVD:

\begin{equation}
    \label{eq:decompose}
     ||A_\theta||_F^2 =\operatorname{tr}\big(A_\theta^\top A_\theta\big) =
     \operatorname{tr}\big(V\Sigma^2 V^\top\big) =\sum_k \sigma_k^2,
\end{equation}
where $\sigma_k$ is the $k$-th singular value of the $A_\theta$. Therefore, the total curl energy essentially constitutes the sum of the squared magnitudes over all principal components for the skew-symmetric Jacobian $A_\theta$. 

Motivated to unpack this structural overlap, we compute and visually analyze the principal components of the skew-symmetric Jacobian $A_\theta$ on ID and OOD data. As depicted in Fig.~\ref{fig:curl_overlap}~(b), the curl energy on ID inputs is dispersed across numerous uniformly weak principal components, while this energy is heavily concentrated into just one or two dominant components for OOD inputs. Therefore, naively summing across all principal components actively degrades performance: \textit{the cumulative energy of numerous weak ID principal components rivals that of the few dominant OOD ones, drowning the discriminative spikes in the overall energy}. This perfectly explains the severe overlap observed in Fig.~\ref{fig:curl_overlap}~(a). And this points to an elegant remedy: rather than summing all the components, we only extract the largest singular value $\sigma_1(A_\theta)$. By retaining only the single dominant rotational component and discarding the remaining principal components, we cleanly extract the distinctive spike that characterizes OOD data, which is precisely the formulation adopted by our \texttt{CurlScore}. As visually confirmed in Fig.~\ref{fig:curl_overlap}~(c), employing the largest singular value as the OOD score achieves a clean separation between ID and OOD inputs, in stark contrast to the heavily overlapping total energy distributions shown in Fig.~\ref{fig:curl_overlap}~(a). Additionally, this separation is further supported by the theoretical analysis.

\begin{prop}[Separation by the largest singular value]
\label{prop:sigma1_sep}
Suppose the skew-symmetric part of the Jacobian decomposes as $A_\theta=R+N$, where $N$ represents diffuse skew-symmetric noise bounded by its spectral norm $\|N\|_2 \le \nu$, and $R$ is a low-rank skew-symmetric spike with a largest singular value $\sigma_1(R)$. Assume further that $R = \mathbf{0}$ for ID inputs, and $\sigma_1(R) > 2\nu$ for OOD inputs. Therefore, by Weyl's inequality~\cite{horn2012matrix}, we have:
    \begin{equation}
        \sigma_1(A_{\rm in})\le\nu<\sigma_1(R)-\nu\le\sigma_1(A_{\rm out}),
    \end{equation}
where $A_{\rm in}$ and $A_{\rm out}$ respectively denote the skew-symmetric part of the Jacobian evaluated on an ID and OOD input. 
\end{prop}
Hence, Proposition~\ref{prop:sigma1_sep} guarantees that the largest singular value separates the ID and OOD inputs with a margin of at least $\sigma_1(R) - 2\nu$. In contrast, the total curl energy affords no such guarantee: as $\|A\|_F^2 = \sum_k \sigma_k^2$ grows with the rank, high-rank ID noise elevates $\|A_{\mathrm{in}}\|_F$ towards $\|A_{\mathrm{out}}\|_F$, which severely compromises the separation. (Proof in Appendix.) 

\subsection{CurlScore: The Largest Singular Value of the Skew-Symmetric Part}
Having established that the largest singular value of $A_\theta$ provides an effective signal, we now formalize the computation of \texttt{CurlScore}. Given a test image $x_0$ and a noise level $t$, 
\begin{equation}
\label{eq:CurlScore}
    \mathrm{CurlScore}(x_0)=\sigma_1\big(A_\theta(x_t,t)\big),\qquad x_t=x_0+\sigma_t\epsilon,
\end{equation}
where $A_\theta=\frac12\big(J_\theta-J_\theta^\top\big)$ is the skew-symmetric part of the score Jacobian $J_\theta=\nabla_x s_\theta$. 

As evident from our OOD score Eq.~\ref{eq:CurlScore}, our \texttt{CurlScore} requires extracting the largest singular value of $A_\theta$. However, computing this directly demands the explicit construction of the full Jacobian, which is computationally intractable at image scales. To address this, we design a matrix-free power iteration approach that estimates $\sigma_1(A_\theta)$ 
solely through repeated matrix-vector products with $A_\theta$, thereby avoiding the explicit construction of the Jacobian. The full procedure is detailed in Algorithm~\ref{alg:curlscore}. In practice, we average the estimates over multiple independent noise draws $\epsilon$ to reduce variance and mitigate the stochasticity introduced by noise addition.

\noindent\textbf{Well-conditioned estimation.} Since $A_\theta$ is skew-symmetric by construction, its singular values occur in exact pairs, i.e., $\sigma_1=\sigma_2,\ \sigma_3=\sigma_4,\dots$, which is also confirmed in the Fig.~\ref{fig:curl_overlap}~(b). The power iteration in Algorithm~\ref{alg:curlscore} estimates $\sigma_1$ by repeatedly applying $A_\theta$ to an initially random vector. Its convergence rate is governed by the gap between $\sigma_1$ and the next distinct singular value: a larger gap requires fewer iterations to converge. For general matrices, the next distinct value is $\sigma_2$, which decelerates convergence when $\sigma_2 \approx \sigma_1$. In contrast, our skew-symmetric construction enforces $\sigma_1=\sigma_2$, so the effective gap is no longer $\sigma_1-\sigma_2$ but the larger $\sigma_1-\sigma_3$, consequently requiring fewer iterations $N$ to converge. We provide the formal proof of this convergence rate in Appendix, and empirically confirm it in the ablation study. 

\begin{table*}[t]
\centering
\setlength\tabcolsep{1.3pt}

\begin{tabular}{l l ccc ccc ccc ccc cc}
\toprule
{ID} & \multirow{2}{*}{Venue}
& \multicolumn{3}{c}{CIFAR-10}
& \multicolumn{3}{c}{CIFAR-100}
& \multicolumn{3}{c}{SVHN}
& \multicolumn{3}{c}{CelebA}
& \multirow{2}{*}{Avg} & \multirow{2}{*}{Worst} \\
\cmidrule(lr){3-5} \cmidrule(lr){6-8} \cmidrule(lr){9-11} \cmidrule(lr){12-14}
OOD &
& C100 & SVHN & CelebA
& C10 & SVHN & CelebA
& C10 & C100 & CelebA
& C10 & C100 & SVHN
& & \\
\midrule
\multicolumn{16}{c}{\textbf{Non-diffusion methods}}\\
\midrule
DoS & AISTATS'21
&0.504 &0.752 &0.456 &0.491 &0.777 &0.520
&0.911 &0.904 &0.956 &0.630 &0.615 &0.808
&0.693 &0.456 \\
TT & arXiv'19
&0.558 &0.714 &0.469 &0.538 &0.648 &0.464
&0.957 &0.961 &0.994 &0.676 &0.655 &0.773
&0.701 &0.464 \\
WAIC & arXiv'18
&0.476 &0.760 &0.469 &0.502 &0.782 &0.530
&0.978 &0.974 &0.955 &0.589 &0.569 &0.793
&0.698 &0.469 \\
\midrule
\multicolumn{16}{c}{\textbf{Diffusion-based methods}}\\
\midrule
NLL & ICLR'21
&0.558 &0.545 &0.599 &0.480 &0.481 &0.484
&0.635 &0.660 &0.636 &0.507 &0.671 &0.753
&0.584 &0.480 \\
IC & ICLR'20
&0.552 &0.540 &0.583 &0.460 &0.469 &0.466
&0.625 &0.653 &0.625 &0.510 &0.673 &0.755
&0.576 &0.460 \\
DDPM-OOD & CVPRW'23
&0.618 &0.944 &0.642 &0.462 &0.870 &0.496
&0.963 &0.972 &0.996 &0.922 &0.928 &0.992
&0.817 &0.462 \\
LMD & ICML'23
&0.601 &0.821 &0.834 &0.569 &0.748 &0.595
&0.780 &0.749 &0.872 &0.886 &0.848 &0.950
&0.771 &0.569 \\
DiffPath & NeurIPS'24
&0.554 &0.729 &0.885 &0.475 &0.724 &0.887
&0.919 &0.941 &0.328 &1.000 &1.000 &0.964
&0.784 &0.328 \\
DiffPathV2 & ICCV'25
&0.535 &0.812 &0.862 &0.483 &0.724 &0.513
&0.969 &0.975 &0.883 &1.000 &0.995 &0.969
&0.810 &0.483 \\
SCOPED & ICLR'26
&0.537 &0.879 &0.883 &0.452 &0.856 &0.822
&0.956 &0.947 &0.998 &0.849 &0.817 &0.997
&0.833 &0.452 \\
GEPC & ICML'26
&0.565 &0.745 &0.938 &0.442 &0.727 &0.919
&0.855 &0.875 &0.841 &0.952 &0.932 &0.949
&0.812 &0.442 \\
EigenScore & ICLR'26
&0.880 &0.810 &0.873 &0.642 &0.661 &0.427
&0.992 &0.982 &0.994 &0.965 &0.944 &0.888
&0.838 &0.427 \\
\midrule

\rowcolor{gray!20} CurlScore &
&0.867 &0.914 &0.879
&0.673 &0.780 &0.697
&0.968 &0.954 &0.961
&0.974 &0.951 &0.984
&\textbf{0.884}  &\textbf{0.673} \\
\rowcolor{gray!20} CurlScore$^{\dagger}$ & \multirow{-2}{*}{Ours}
&0.893  &0.935  &0.899
&0.687  &0.790  &0.694
&0.993  &0.985  &0.986
&0.983  &0.973  &0.988
&0.901  &0.687   \\

\bottomrule
\end{tabular}
\caption{Main OOD detection results (AUROC~$\uparrow$) on the standard benchmark. Avg and Worst are the mean and the minimum AUROC over the test pairs. \textbf{Bold} marks the best mean and worst-case. Baselines are taken from~\citet{shoushtari2026eigenscore}, except SCOPED (our re-implementation) and GEPC (official code). CurlScore$^{\dagger}$~(Oracle) is an upper bound obtained with per pair noise-level selection using an OOD validation set, it is not a deployable configuration and is excluded from the ranking.}
\label{tab:main_results}
\end{table*}
\subsection{From Diffusion to Flow Matching Vector Fields}
Our \texttt{CurlScore} measures the non-conservativeness of a learned vector field, which is an informative OOD signal whenever the model aims to learn a gradient field. The most immediate instance outside diffusion is Flow Matching~\cite{lipman2023flow,liu2023flow}, which learns a velocity field directly rather than a score. For Gaussian probability paths the marginal velocity field is an affine function of the score, $v_t(x) = a(t)x + b(t)s_t(x)$, where the coefficients $a(t)$ and $b(t)$ depend solely on the schedule. Differentiating with respect to $x$ yields $\nabla_x v_t = a(t)I + b(t)\nabla_x s_t$. Since the term $a(t)I$ is symmetric, hence
\begin{equation}
    \frac12\big(\nabla_x v_t - (\nabla_x v_t)^\top\big) = b(t)A_\theta.
\end{equation}
Therefore, \texttt{CurlScore} can be applied to flow matching models, simply by replacing the skew-symmetric part of the score Jacobian with that of the velocity Jacobian. 
\section{Experiments}
\label{sec:exp}
\subsection{Setup}
\noindent\textbf{Dataset.} In line with \citet{shoushtari2026eigenscore}, we evaluate the performance of our method using standard, widely adopted OOD detection image benchmarks for generative models. We use four test sets as our ID/OOD datasets, namely CIFAR-10~\cite{krizhevsky2009learning}, CIFAR-100~\cite{krizhevsky2009learning}, SVHN~\cite{netzer2011reading}, and CelebA~\cite{liu2015deep}. Additionally, we evaluate our method on the large-scale ImageNet~\cite{deng2009imagenet} benchmark with SVHN~\cite{netzer2011reading} and Textures~\cite{cimpoi2014describing} as the OOD datasets.

\noindent\textbf{Model.} For the evaluation experiments on diffusion models, we utilize the pre-trained diffusion model using the EDM framework of \cite{karras2022elucidating}. And we use the same model weights released by~\citet{shoushtari2026eigenscore} to ensure the fair comparison. 
For the large-scale ImageNet benchmark, we use the publicly released unconditional iDDPM model from~\citet{nichol2021improved}. 

\noindent\textbf{Evaluation Metrics.} We use AUROC as the main evaluation metric, where a higher value indicates better performance. 

\noindent\textbf{Implementation Details.} For all experiments, \texttt{CurlScore} extracts the largest singular value of the skew-symmetric Jacobian, estimated via a matrix-free power iteration of $N=5$ steps and averaged over $8$ noise draws. For each evaluation pair, we use $500$ ID and $500$ OOD test images. 

\subsection{Results}
\subsubsection{Main Results on the standard benchmarks.} 
Table~\ref{tab:main_results} compares the performance of a wide range of recent baseline methods and our \texttt{CurlScore}. Empirically, our \texttt{CurlScore} yields the \emph{state-of-the-art} OOD detection performance with the highest average AUROC of $0.884$ among all compared methods. Specifically, it outperforms the strongest baseline EigenScore~\cite{shoushtari2026eigenscore} by $0.046$ in the average AUROC, and surpasses all recent diffusion-based methods, such as SCOPED~\cite{barkley2026scoped}, GEPC~\cite{rouzoumka2026gepc}, and DiffPath-V2~\cite{abdi2025zero}. Furthermore, when a small amount of labeled validation OOD data is available to tune the multi-timestep aggregation, the average AUROC of our \texttt{CurlScore} increases to $0.901$, indicating a high performance ceiling for our score. 

\begin{table}[t]
    \centering
    
    \begin{tabular}{l cc c}
    \toprule
    {ID}
    & \multicolumn{2}{c}{ImageNet-1K}
    & \multirow{2}{*}{Avg.} \\
    \cmidrule(lr){2-3}  
    OOD 
    & SVHN & Texture
    & \\
    \midrule

    NLL &0.138 &0.538 & 0.338\\
    DDPM-OOD &0.454 &0.677 &0.565\\
    LMD &0.745 &0.413 &0.579 \\
    DiffPath &0.843 &0.582  &0.713\\
    EigenScore &0.616 &0.568 &0.592\\
    \midrule
    
    \rowcolor{gray!20}  \texttt{CurlScore} &0.969 &0.662 &\textbf{0.816} \\ 
    \bottomrule
\end{tabular}
\caption{OOD detection evaluation results (AUROC~$\uparrow$) on the ImageNet benchmark.}
\label{tab:imagenet_result}
\end{table}

\subsubsection{Our \texttt{CurlScore} achieves competitive performance across all ID vs. OOD pairs.}
Beyond the average performance, our \texttt{CurlScore} is also the most robust OOD detector. Its worst-case AUROC remains at $0.673$ across all the test pairs. In contrast, all other baseline methods fail to maintain good performance across all test pairs, dropping to as low as $0.427$ (EigenScore) and $0.328$ (DiffPath). These results demonstrate that our method remains robust across a wide variety of distribution shifts.

\subsubsection{\texttt{CurlScore} scales to the large-scale ImageNet benchmark.}
We further evaluate on the large-scale ImageNet setting. As shown in Table~\ref{tab:imagenet_result}, our \texttt{CurlScore} achieves the best OOD detection performance with the highest average AUROC of $0.816$, outperforming the strongest baseline DiffPath ($0.713$) by $0.103$ in the average AUROC. These experimental results indicate that our \texttt{CurlScore} scales effectively to the large-scale ImageNet benchmark.

\subsubsection{Our \texttt{CurlScore} is also applicable to flow matching.}
As noted in the method section, our \texttt{CurlScore} is not limited to diffusion models but can also be adapted to various generative frameworks, such as flow matching. To verify this, we evaluate our approach against several baselines on the 1-Rectified Flow model~\cite{liu2023flow} trained on CIFAR-10. As shown in the Table~\ref{tab:flow_matching}, our \texttt{CurlScore} achieves highly competitive performance, vastly outperforming all baseline approaches with the average AUROC of $0.789$. This demonstrates that \texttt{CurlScore} provides a reliable OOD signal across different generative paradigms.

\begin{table}[t]
    \centering
    \begin{tabular}{l ccc c}
    \toprule
    {ID}
    & \multicolumn{3}{c}{CIFAR-10}
    & \multirow{2}{*}{Avg} \\
    \cmidrule(lr){2-4}  
    OOD 
    & C100 & SVHN & CelebA
    & \\
    \midrule
    NLL &0.533 &0.242 &0.770 &0.515 \\
    velocity-norm &0.532 &0.423 &0.629 &0.528  \\
    \midrule
    
    \rowcolor{gray!20}  \texttt{CurlScore} &0.804 &0.837 &0.727 &\textbf{0.789} \\ 
    \bottomrule
\end{tabular}
    \caption{OOD detection evaluation results (AUROC~$\uparrow$) on the \textbf{1-RectifiedFlow}.}
    \label{tab:flow_matching}
\end{table}

\subsection{Ablation Study}

\subsubsection{The discriminative signal comes from the skew-symmetric part of the Jacobian.}
A crucial question regarding our \texttt{CurlScore} is whether the skew-symmetric component of the Jacobian truly carries a superior OOD signal. To investigate this, we compare the OOD detection performance achieved by computing $\sigma_1$ on the skew-symmetric component $A_\theta$, the symmetric component, and the full Jacobian. As shown in Table~\ref{tab:jacobian_part}, the skew-symmetric component extracted by our \texttt{CurlScore} contains the most informative OOD signals, achieving the highest AUROC of $0.918$ and the lowest FPR95 of $0.332$. These results confirm that the skew-symmetric component leveraged by our method is the most effective signal source for OOD detection.

\begin{table}[t]
    \centering
    \begin{tabular}{l cc}
    \toprule
    OOD Signal & AUROC ($\uparrow$) & FPR95 ($\downarrow$) \\
    \midrule
    $\sigma_1(\frac12\big(J_\theta+J_\theta^\top\big))$  & 0.835 & 0.572 \\
    $\sigma_1(J_\theta)$ & 0.861 & 0.502 \\
    \midrule
    \rowcolor{gray!20} $\sigma_1(A_\theta)$ (ours) &  \textbf{0.918} & \textbf{0.332} \\
    \bottomrule
    \end{tabular}
     \caption{Ablation on the Jacobian part read by $\sigma_1$.}
    \label{tab:jacobian_part}
\end{table}

\begin{figure}[t]
    \centering
    \includegraphics[width=0.9\linewidth]{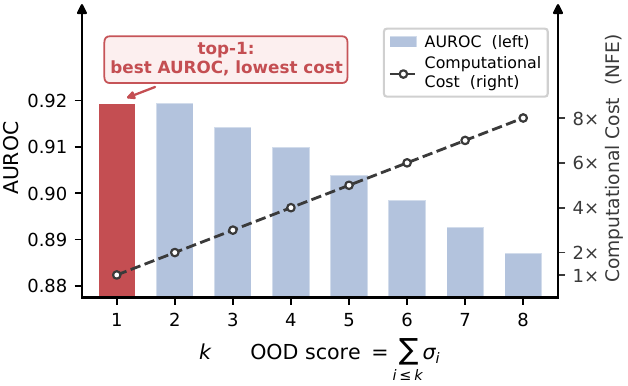}
    \caption{Performance and computational cost of reading different numbers of singular values.}
    \label{fig:topk}
\end{figure}

\begin{table}[t]
    \centering
    \begin{tabular}{l ccc c}
    \toprule
    \multirow{2}{*}{Power iterations $N$} & \multicolumn{3}{c}{C10 vs.} &\multirow{2}{*}{Avg} \\
    \cmidrule(lr){2-4}
     & C100 & SVHN & CelebA &  \\
    \midrule
    1 & 0.832 & 0.882 & 0.877 & 0.864 \\
    3 & 0.865 & 0.919 & 0.875 & 0.886 \\
     5 & 0.867 & 0.914 & 0.881 & 0.887 \\
    10 & 0.866 & 0.913 & 0.882 & 0.887 \\
    20 & 0.866 & 0.914 & 0.879 & 0.886 \\
    40 & 0.866 & 0.913 & 0.880 & 0.886 \\
    \midrule
    Noise draws $n_d$ & C100 & SVHN & CelebA & Avg \\
    \midrule
    1 & 0.842 & 0.875 & 0.850 & 0.855 \\
    2 & 0.858 & 0.896 & 0.866 & 0.873 \\
    4 & 0.867 & 0.909 & 0.875 & 0.884 \\
    8 & 0.867 & 0.914 & 0.879 & 0.887 \\
    16 & 0.870 & 0.921 & 0.883 & 0.891 \\
    \bottomrule
    \end{tabular}
    \caption{Ablation on the noise draws and power iterations.}
    \label{tab:sensitivity}
\end{table}

\begin{table}[t]
    \centering
    \setlength\tabcolsep{1.2pt}
    {\small
    \begin{tabular}{l ccccc}
    \toprule
    Method & DiffPath & DDPM-OOD & LMD & EigenScore & \texttt{CurlScore} \\
    \midrule
    NFE      & 10   & 350   & 10{,}000 & 300  & 20 \\
    Time (s) & 0.01 & 1.08  & 2.63    & 16.39   & 1.62 \\
    \bottomrule
    \end{tabular}
    }
    \caption{The NFE and computation time comparisons.}
    \label{tab:nfe}
\end{table}

\subsubsection{Utilizing the largest singular value is the most effective.}
To verify that relying solely on the top singular value is the most effective choice, we compare $\sigma_1$ against the cumulative partial sums $\sum_{i\le k}\sigma_i$. As illustrated in Fig.~\ref{fig:topk}, the AUROC degrades as more singular values are incorporated, dropping from $0.919$ at $k=1$ to $0.887$ at $k=8$. 
And relying solely on $\sigma_1$ is the most computationally efficient. Thus, reading $\sigma_1$ alone is both the most discriminative and time-efficient.

\subsubsection{Sensitivity to the noise draws and power iterations.}
Our \texttt{CurlScore} has two key hyperparameters, power iteration steps $N$ and noise samples $n_d$, which jointly determine the estimation accuracy of $\sigma_1(A_\theta)$. Specifically, $N$ dictates power iteration convergence, while $n_d$ regulates Monte Carlo averaging over noise draws. Table~\ref{tab:sensitivity} presents the ablation results for the two hyperparameters. Regarding $N$ first, power iteration converges rapidly unless the iteration count is extremely small, exactly as predicted by our well-conditioned constructed matrix $A_\theta$ discussed above. As for $n_d$, our \texttt{CurlScore} similarly maintains strong stability unless the number of samples is set to an excessively small value. Across all our experiments, we set $n_d=8$ and $N=5$ to achieve stable OOD detection performance.

\subsubsection{Computational Efficiency.}
To analyze the computational efficiency of our \texttt{CurlScore}, we evaluate it across two metrics: theoretical Number of Function Evaluations (NFE) and empirical per-image runtime. As shown in Table~\ref{tab:nfe}, \texttt{CurlScore} is highly computationally efficient. Compared to alternative methods that also extract high-order spectral information, such as EigenScore, our method achieves pronounced computational efficiency. This benefit is attributed to the well-conditioned properties of our constructed skew-symmetric matrix $A_\theta$, allowing power iteration to converge in far fewer steps. 

\section{Limitations and Discussion}

\paragraph{\texttt{CurlScore} is not uniformly the best detector.}

We candidly acknowledge that on certain test pairs where existing methods have already achieved near-perfect separation, these methods retain their edge. For example, when SVHN serves as the ID test dataset, EigenScore maintains its lead (average AUROC $0.99$ vs. ours $0.96$). 
Our advantages instead concentrate on difficult test pairs where existing methods fail. Notably, on CIFAR-100 vs. CelebA, EigenScore drops below random guessing (AUROC $0.427$), whereas our \texttt{CurlScore} achieves the AUROC of $0.697$. We view this pattern as evidence of complementarity rather than a methodological flaw. A score reading the same OOD signal would rise and fall together with existing methods, \texttt{CurlScore} instead follows a distinctly different trend across test pairs, indicating that it extracts a different OOD signal (Further discussions in Appendix). Consistently, its worst-case AUROC in Table~\ref{tab:main_results} is the highest among all methods.

\paragraph{Extension to scientific generative models.}
\texttt{CurlScore} is not confined to the visual domain. As diffusion and flow-matching models are increasingly deployed in scientific applications such as protein design~\cite{watson2023novo}, materials discovery~\cite{zeni2025generative}, and weather forecasting~\cite{price2025probabilistic}, queries outside the ID distribution can yield plausible yet unreliable outputs, making OOD detection a pressing need. As \texttt{CurlScore} only reads the skew-symmetric part of a pretrained score or velocity field, it applies to such models without retraining or architectural modifications. The study of \texttt{CurlScore} on scientific generative models is thus a promising direction for future work.

\section{Conclusion}
In this paper, we propose \texttt{CurlScore}, a simple yet effective training-free OOD detection method for pretrained diffusion models, which reads the skew-symmetric (curl) part of the score Jacobian. Our \texttt{CurlScore} demonstrates superior efficacy on various benchmarks, achieving the \emph{state-of-the-art} OOD detection performance. 
Thorough theoretical and ablation analyses are conducted to reveal the key insights and to explain the working mechanism of our method.

\section*{Acknowledgments}
This work was supported in part by the National Natural Science Foundation of China under Grant 62372033, in part by the Natural Science Foundation of Beijing Municipality under Grant L252025, and in part by the Beijing Municipal Science and Technology Commission under Grant 261100005326003. 

\bibliography{main}

\clearpage
\appendix

\renewcommand{\thelemma}{A.\arabic{lemma}}
\renewcommand{\theprop}{A.\arabic{prop}}
\renewcommand{\theassumption}{A.\arabic{assumption}}
\renewcommand{\theequation}{A.\arabic{equation}}

\setcounter{equation}{0}
\setcounter{prop}{0}

\section{Appendix}

\section{Theorem and Proof}

\subsection{Derivation of Remark~1}
\begin{proof}
Fix a noise level $t>0$, the noised ID marginal distribution is given by the Gaussian convolution:
\begin{equation}
  p_t(x)=\int_{\mathbb{R}^d} p_0(x_0)\,\mathcal{N}(x;x_0,\sigma_t^2 I)\,dx_0,
\end{equation}
where $p_0$ is the clean ID density. 

Since the Gaussian kernel is strictly positive and infinitely differentiable, $p_t(x)>0$ for every $x$. Furthermore, because $x$ enters the integral solely through this kernel, which is infinitely differentiable with bounded and integrable derivatives of all orders, it follows that $p_t\in C^{\infty}(\mathbb{R}^d)$. Since $p_t$ is positive and smooth, $\log p_t\in C^{\infty}(\mathbb{R}^d)$.

By definition, the ideal score is a gradient field $s_t^\star=\nabla_x\log p_t$, so its Jacobian is the Hessian of the scalar potential $\log p_t$,
\begin{equation}
  \nabla_x s_t^\star \;=\; \nabla_x^2\log p_t,
  \qquad
  \big[\nabla_x^2\log p_t\big]_{ij}=\frac{\partial^2\log p_t}{\partial x_i\,\partial x_j}.
\end{equation}

Given that $\log p_t\in C^{\infty}(\mathbb{R}^d)$, it is twice continuously differentiable. Thus, Schwarz's theorem gives $\partial_i\partial_j\log p_t=\partial_j\partial_i\log p_t$ for all $i,j$, and the Hessian is symmetric $(\nabla_x s_t^\star)^\top=\nabla_x s_t^\star$. Its skew-symmetric part therefore vanishes at every $x$,
\begin{equation}
  A_t^\star \;=\; \tfrac12\big(\nabla_x s_t^\star-(\nabla_x s_t^\star)^\top\big) \;=\; \mathbf{0}.
\end{equation}

Finally, decompose the learned score as $s_\theta=s_t^\star+e_\theta$. Differentiating yields $J_\theta=\nabla_x s_\theta=\nabla_x s_t^\star+\nabla_x e_\theta$. Since the map $M\mapsto\tfrac12(M-M^\top)$ is linear,
\begin{equation}
\begin{aligned}
    A_\theta  &\;=\; \tfrac12\big(J_\theta-J_\theta^\top\big) \;=\; \underbrace{A_t^\star}_{=\,\mathbf{0}} \,+\, \tfrac12\big(\nabla_x e_\theta-(\nabla_x e_\theta)^\top\big)\\
  &=\; \tfrac12\big(\nabla_x e_\theta-(\nabla_x e_\theta)^\top\big).
\end{aligned}
\end{equation}

This completes the proof of Remark~1.
\end{proof}

\subsection{Proof of Proposition~1}
\label{app:id_proof}
Throughout, $e_\theta(\cdot,t)=s_\theta(\cdot,t)-s_t^\star$ denotes the score approximation error, with $e_\theta^{(i)}$ being its $i$-th component ($i=1,\dots,d$). And $B(x,r)=\{y:\|y-x\|_2\le r\}$ is the closed ball of radius $r$ centered at $x$. For a square matrix $G$, we denote $\operatorname{sym}(G)=\tfrac12(G+G^\top)$ and $\operatorname{skew}(G)=\tfrac12(G-G^\top)$.

\begin{assumption}[Local accuracy and smoothness]
  \label{asm:local}
  Fix a noise level $t>0$ and constants $\delta_t,M_t>0$. For every noised ID point $x_t=x_0+\sigma_t\epsilon$ ($x_0$ a clean ID sample), assume that on the ball $B\big(x_t,\,2\sqrt{\delta_t/M_t}\big)$ the score error is bounded in value and in curvature: for all $y$ in that ball and all $i=1,\dots,d$,
  \begin{equation}
      |e_\theta^{(i)}(y,t)|\le \delta_t,
      \qquad
      \big\|\nabla_x^2 e_\theta^{(i)}(y,t)\big\|_{\mathrm{op}}\le M_t .
  \end{equation}
\end{assumption}
The assumption~\ref{asm:local} is the precise form of the local accuracy and smoothness hypothesis stated informally in Proposition~1.
  
\begin{lemma}[Gradient interpolation on a ball]
\label{lem:interp}
  Let $f$ be twice continuously differentiable on an open set containing $B(x,r)$, and suppose $|f(y)|\le\delta$ and $\|\nabla^2 f(y)\|_{\mathrm{op}}\le M$ for all $y\in B(x,r)$. Then
\begin{equation}
\label{eq:interp}
    \|\nabla f(x)\|_2 \;\le\; \frac{2\delta}{r}+\frac{Mr}{2}.
\end{equation}
In particular, if $r\ge 2\sqrt{\delta/M}$, then $\|\nabla f(x)\|_2\le 2\sqrt{\delta M}$. This is a spherical variant of the classical Landau-Kolmogorov interpolation inequality, which bounds the first derivative using the function itself and its second derivative.
\end{lemma}
\begin{proof}
If $\nabla f(x)=0$, the claim is trivial. Thus, assume $\nabla f(x)\neq 0$, and set $u=\nabla f(x)/\|\nabla f(x)\|_2$ and $h=r\,u$, so that $x+h\in B(x,r)$. By Taylor's theorem, there exists a point $\xi$ on the line segment $[x,x+h]\subset B(x,r)$ with:
\begin{equation}
    f(x+h)=f(x)+\nabla f(x)^\top h+\tfrac12\, h^\top\nabla^2 f(\xi)\,h .
\end{equation}
Here $\nabla f(x)^\top h=r\,\|\nabla f(x)\|_2$, while $|f(x+h)|,|f(x)|\le\delta$ and $|h^\top\nabla^2 f(\xi)h|\le\|\nabla^2 f(\xi)\|_{\mathrm{op}}\|h\|_2^2\le M r^2$. Substituting these into the above equation, we obtain:
\begin{equation}
\begin{aligned}
    r\,\|\nabla f(x)\|_2 &\le 2\delta+\tfrac12 M r^2, \\
    \|\nabla f(x)\|_2  &\le \frac{2\delta}{r}+\frac{Mr}{2}.
\end{aligned}
\end{equation}
Regarding the latter claim, viewing the right-hand side of Eq.~\eqref{eq:interp} as a function of the radius $\rho$, it attains its minimum $2\sqrt{\delta M}$ at $\rho^\star=2\sqrt{\delta/M}$. If $r\ge\rho^\star$, the hypotheses hold equally on the smaller ball $B(x,\rho^\star)\subseteq B(x,r)$. Thus, applying \eqref{eq:interp} to this ball yields $\|\nabla f(x)\|_2\le 2\sqrt{\delta M}$.
\end{proof}

\noindent\textbf{Proof of Proposition~1}
\begin{proof}
    For any square matrix $G$, its symmetric and skew-symmetric parts are orthogonal under the Frobenius inner product. Indeed, for $S=\operatorname{sym}(G)$ and $A=\operatorname{skew}(G)$, we have
    \begin{equation}
        \langle S,A\rangle_F=\operatorname{tr}(SA)=\operatorname{tr}\big((SA)^\top\big)=-\operatorname{tr}(SA),
    \end{equation}
    so that $\langle S,A\rangle_F=0$. Since $S+A=G$, expanding $\|G\|_F^2$ gives:
    \begin{equation}
    \begin{aligned}
        \|G\|_F^2
        &= \langle S+A,\;S+A\rangle_F \\
        &= \|S\|_F^2
         + 2\underbrace{\langle S,A\rangle_F}_{=\,0}
         + \|A\|_F^2 \\
        &= \|\operatorname{sym}(G)\|_F^2+\|\operatorname{skew}(G)\|_F^2 .
    \end{aligned}
    \end{equation}
    Discarding the first term on the right gives $\|\operatorname{skew}(G)\|_F\le\|G\|_F$. By the Remark~1, $A_\theta(x_t,t)=\operatorname{skew}\!\big(\nabla_x e_\theta(x_t,t)\big)$. 
    Combining these yields:
    \begin{equation}
        \label{eq:step2}
        \|A_\theta(x_t,t)\|_F\le\|\nabla_x e_\theta(x_t,t)\|_F .
    \end{equation}

    By Assumption~\ref{asm:local}, each component $e_\theta^{(i)}(\cdot,t)$ satisfies the hypotheses of Lemma~\ref{lem:interp} on the ball $B\big(x_t,2\sqrt{\delta_t/M_t}\big)$ with $\delta=\delta_t$ and $M=M_t$, and this radius satisfies the condition $r\ge 2\sqrt{\delta/M}$ with equality. Thus, it holds for every $i$ that $\|\nabla_x e_\theta^{(i)}(x_t,t)\|_2\le 2\sqrt{\delta_t M_t}$.
     Since the $i$-th row of the Jacobian $\nabla_x e_\theta$ is exactly $\nabla_x e_\theta^{(i)}$, summing the squares over $i$ yields:
    \begin{equation}
        \|\nabla_x e_\theta(x_t,t)\|_F^2
        =\sum_{i=1}^d\big\|\nabla_x e_\theta^{(i)}(x_t,t)\big\|_2^2
        \le 4d\,\delta_t M_t .
    \end{equation}
    Taking the square root of both sides gives:
    \begin{equation}
        \|A_\theta(x_t,t)\|_F\le 2\sqrt{d}\,\sqrt{\delta_t M_t},
    \end{equation}
    which is the claim with $C_d=2\sqrt{d}$.
\end{proof}

\subsection{Proof of Proposition~2}
\label{app:sigma1_proof}
\begin{lemma}[Weyl's inequality for singular values]
  \label{lem:weyl}
  Let $X,E\in\mathbb{R}^{m\times n}$. Then for every index $k$,
  \begin{equation}
  \label{eq:weyl}
      |\sigma_k(X+E)-\sigma_k(X)|\le\|E\|_2 .
  \end{equation}
\end{lemma}
This is the singular value variant of Weyl's inequality, which serves as the general-matrix analog of the classical statement for eigenvalues of Hermitian matrices~\cite{horn2012matrix}. While our proof only utilizes the $k=1$ case, namely $\sigma_1(X+E)\ge\sigma_1(X)-\|E\|_2$, we provide the proof for the general case below for the sake of completeness.

\begin{proof}
    The proof is based on the Courant--Fischer min--max theorem, applying it to the positive semi-definite matrix $M^\top M$. Since $\|Mx\|_2^2=x^\top M^\top M x$ and $\sigma_k(M)=\lambda_k(M^\top M)^{1/2}$, taking the square root of both sides of the min--max formula yields, for any $M\in\mathbb{R}^{m\times n}$, 
    \begin{equation}
    \label{eq:courant_fischer}
        \sigma_k(M)=\min_{\dim\mathcal{S}=n-k+1}\
        \max_{x\in\mathcal{S},\,\|x\|_2=1}\|Mx\|_2 .
    \end{equation}
    
    Fix a subspace $\mathcal{S}\subseteq\mathbb{R}^{n}$ with $\dim\mathcal{S}=n-k+1$. For every unit vector $x\in\mathcal{S}$, 
    \begin{equation}
    \|(X+E)x\|_2\le\|Xx\|_2+\|Ex\|_2\le\|Xx\|_2+\|E\|_2 .
    \end{equation}
    
    Taking the maximum over such $x$ yields: 
    \begin{equation}
    \max_x\|(X+E)x\|_2\le\max_x\|Xx\|_2+\|E\|_2.
    \end{equation}
    
    Taking the minimum over all such $\mathcal{S}$ in Eq.~\eqref{eq:courant_fischer} yields:
    \begin{equation}
    \label{eq: ineq_1}
        \sigma_k(X+E)\le\sigma_k(X)+\|E\|_2.
    \end{equation}
    
    Applying this bound with $X+E$ in place of $X$ and $-E$ in place of $E$ gives:
    \begin{equation}
    \label{eq: ineq_2}
        \sigma_k(X)\le\sigma_k(X+E)+\|E\|_2
    \end{equation}

    Combining the Eq.~\eqref{eq: ineq_1} and the Eq.~\eqref{eq: ineq_2}:
    \begin{equation}
        \begin{aligned}
            \text{(i)} \quad &\sigma_k(X+E)\le\sigma_k(X)+\|E\|_2\ \\
            &\Longrightarrow\ \sigma_k(X+E)-\sigma_k(X) \le \|E\|_2  \\
            \text{(ii)}\quad &\sigma_k(X)\le\sigma_k(X+E)+\|E\|_2\ \\ 
            &\Longrightarrow\ \sigma_k(X+E)-\sigma_k(X) \ge -\|E\|_2
        \end{aligned}
    \end{equation}
    
    Hence, Weyl's inequality for singular values holds. When $k=1$, we have $\sigma_1(\cdot)=\|\cdot\|_2$, and this inequality reduces to the reverse triangle inequality for the spectral norm.
\end{proof}

\paragraph{Assumptions.}
Proposition~2 posits a \emph{spiked model} for the skew-symmetric part: 
$A_\theta=R+N$, where $N$ represents diffuse skew-symmetric noise bounded by its spectral norm $\|N\|_2 \le \nu$, and $R$ is a low-rank skew-symmetric spike with a largest singular value $\sigma_1(R)$. Since the rank of a real skew-symmetric matrix is always even and its singular values appear in pairs, the smallest such spike has rank two with $\sigma_1(R)=\sigma_2(R)$.  For ID inputs, $R=\mathbf{0}$, whereas for OOD inputs, $\sigma_1(R)>2\nu$. Accordingly, we denote $A_{\mathrm{in}}=N_{\mathrm{in}}$ and $A_{\mathrm{out}}=R+N_{\mathrm{out}}$, with $\|N_{\mathrm{in}}\|_2,\|N_{\mathrm{out}}\|_2\le\nu$. Assuming the same noise level $\nu$ for both cases, the discrepancy between the two types of samples stems solely from the spike $R$.

This spiked model serves as an idealized abstraction of the spectrum observed in Figure~2.(b): for ID inputs, the singular values are of comparable magnitude, whereas for OOD inputs, they drop sharply after the first pair.

\paragraph{Separation by $\sigma_1$.}
\begin{proof}
    On the ID side, the bound is immediate, since $A_{\mathrm{in}}=N_{\mathrm{in}}$ gives $\sigma_1(A_{\mathrm{in}})=\|N_{\mathrm{in}}\|_2\le\nu$. 

    For the OOD side, applying Lemma~\ref{lem:weyl} with $k=1$ and setting $X=R$, $E=N_{\mathrm{out}}$ gives:
    \begin{equation}
    \begin{aligned}
        \sigma_1(A_{\mathrm{out}})&=\|R+N_{\mathrm{out}}\|_2\ge\|R\|_2-\|N_{\mathrm{out}}\|_2 \\
        &=\sigma_1(R)-\|N_{\mathrm{out}}\|_2\ge\sigma_1(R)-\nu .
    \end{aligned}
    \end{equation}

    Since $\sigma_1(R)>2\nu$ implies $\sigma_1(R)-\nu>\nu$, the two sides are strictly separated,
    \begin{equation}
    \sigma_1(A_{\mathrm{in}})\le\nu<\sigma_1(R)-\nu\le\sigma_1(A_{\mathrm{out}}),
    \end{equation}
    therefore, any threshold in the interval $(\nu,\,\sigma_1(R)-\nu)$ can correctly separate the two classes, with a margin of at least $\sigma_1(R)-2\nu$. The noise $N$ enters this margin only through its spectral norm, so the margin does not depend on the rank of $N$.
\end{proof}

\paragraph{Degradation of the total energy.}
\begin{proof}
    Since the total curl energy $\|A\|_F^2=\sum_k\sigma_k(A)^2$ accumulates every singular value, it is highly sensitive to the rank of the noise. Formally, let the rank of $N_{\mathrm{in}}$ be $r$ (which must be even) with all its singular values equal to $\nu$. Furthermore, we suppose the OOD input contains this identical noise term, along with a rank-2 skew-symmetric spike $R$ that is Frobenius-orthogonal to it, satisfying $\|R\|_F^2=2\sigma_1(R)^2$. Then,
    \begin{equation}
        \|A_{\mathrm{in}}\|_F^2=r\nu^2,\qquad \|A_{\mathrm{out}}\|_F^2=2\sigma_1(R)^2+r\nu^2 .
    \end{equation}

    The gap in squared energy is a constant $2\sigma_1(R)^2$, but the relative separation vanishes as the noise rank $r$ grows:
    \begin{equation}
        \frac{\|A_{\mathrm{out}}\|_F-\|A_{\mathrm{in}}\|_F}{\|A_{\mathrm{in}}\|_F}
        =\sqrt{1+\frac{2\sigma_1(R)^2}{r\nu^2}}-1\;\xrightarrow[r\to\infty]{}\;0.
    \end{equation}
    
    Because the noise rank varies across inputs, an ID input with a larger $r$ may carry more total energy than an OOD input. In contrast, the $\sigma_1$ gap discussed above remains unaffected by $r$.
\end{proof}

\subsection{Convergence Analysis of Algorithm~1}
\begin{prop}[Convergence of Algorithm~1]
\label{prop:pi_convergence}
Let $A\in\mathbb{R}^{d\times d}$ be skew-symmetric, so that its singular values occur in pairs, $\sigma_1=\sigma_2\ge\sigma_3=\sigma_4\ge\cdots\ge 0$, and assume the spectral gap $\sigma_1>\sigma_3$. Let $v_\ell$ denote the iterative vector after $\ell$ iterations in Algorithm~1, initialized by a unit vector $v_0$ that has a non-zero projection onto the principal eigenspace of $A^\top A$, and let $\sigma^{(\ell)}=\Vert{}Av_\ell\Vert{}_2$ be the corresponding estimate of $\sigma_1$. Then,
\begin{equation}
    0\;\le\;\sigma_1-\sigma^{(\ell)}\;\le\;\sigma_1\,\tan^2\theta_0\,\big(\sigma_3/\sigma_1\big)^{4\ell},
\end{equation}
where $\theta_0$ denotes the angle between $v_0$ and the principal eigenspace. The convergence rate is determined by the ratio $\sigma_3/\sigma_1$, and is thus dictated by the gap between $\sigma_1$ and $\sigma_3$, rather than by $\sigma_2/\sigma_1$.

\end{prop}

\begin{proof}
Since $A$ is a real skew-symmetric matrix, $M:=A^\top A=-A^2$ is symmetric positive semi-definite. Its eigenvalues are the squared singular values $\sigma_k^2$ of $A$, which appear in identical pairs. Thus, every distinct eigenvalue of $M$ has an even multiplicity. In particular, the largest eigenvalue $\mu_1=\sigma_1^2$ is at least doubly degenerate, with its principal eigenspace denoted by $E_1$. Based on the spectral gap assumption, the next distinct eigenvalue is $\mu_3=\sigma_3^2 < \mu_1$.

In each iteration of the loop, we first execute $u\gets Av$ and then $v\gets A^\top u$. Since normalization is applied after each step, we have $v_\ell\propto A^\top A\,v_{\ell-1}=Mv_{\ell-1}$. Because the normalization preserves the vector's direction, $v_\ell$ is the normalized power iteration vector of $M$ after $\ell$ steps.

Since $M$ is symmetric, both $E_1$ and its orthogonal complement are invariant under $M$. We can decompose $v_\ell$ as $v_\ell=\cos\theta_\ell\,e_\ell+\sin\theta_\ell\,f_\ell$, where $e_\ell \in E_1$ and $f_\ell \perp E_1$ are unit vectors, $\theta_\ell$ represents the angle between $v_\ell$ and $E_1$. Applying $M$ once amplifies the component in $E_1$ by $\mu_1$ and scales the orthogonal component by at most $\mu_3$. So after $\ell$ iterations:
\begin{equation}
\label{eq:pi_angle}
    \tan\theta_\ell\;\le\;\tan\theta_0\,\big(\mu_3/\mu_1\big)^{\ell}\;=\;\tan\theta_0\,\big(\sigma_3/\sigma_1\big)^{2\ell}.
\end{equation}

Because $E_1$ corresponds to the eigenspace of $M$, the cross term vanishes. And since $M$ is positive semi-definite, the remaining term is nonnegative, yielding:
\begin{equation}
    v_\ell^\top M v_\ell=\cos^2\theta_\ell\,\mu_1+\sin^2\theta_\ell\,f_\ell^\top M f_\ell\ge\cos^2\theta_\ell\,\mu_1.
\end{equation}
Hence,
\begin{equation}
    \sigma_1\cos\theta_\ell\;\le\;\sigma^{(\ell)}=\|Av_\ell\|_2=\sqrt{v_\ell^\top M v_\ell}\;\le\;\sigma_1,
\end{equation}
where the upper bound holds because $\mu_1$ is the largest eigenvalue of $M$.

Since $\theta_0<\pi/2$, Eq.~\eqref{eq:pi_angle} ensures that $\theta_\ell$ strictly remains within the interval $[0, \pi/2)$. On this interval, we have $1-\cos\theta\le\tan^2\theta$, since it can be reduced to $\cos^2\theta\le1+\cos\theta$. Combining with the lower bound above and squaring the Eq.~\eqref{eq:pi_angle}:
\begin{equation}
\begin{aligned}
    \sigma_1-\sigma^{(\ell)}\; &\le\;\sigma_1\big(1-\cos\theta_\ell\big)\;\le\;\sigma_1\tan^2\theta_\ell\; \\
    &\le\;\sigma_1\tan^2\theta_0\,\big(\sigma_3/\sigma_1\big)^{4\ell}.
\end{aligned}
\end{equation}

This completes the proof.
\end{proof}

\section{Implementation Details}
\subsection{Models and Checkpoints}
All experimental results we report are computed from publicly available pretrained checkpoints, and no models were trained or fine-tuned in this work. For the CIFAR-10, CIFAR-100, SVHN and CelebA benchmarks, we use the four unconditional EDM checkpoints at $32\times32$ resolution released by \citet{shoushtari2026eigenscore}~\footnote{https://github.com/wustl-cig/EigenScore}. 
For the ImageNet benchmark, we use the publicly released unconditional iDDPM model at $64\times64$ resolution of \citet{nichol2021improved}~\footnote{https://github.com/openai/improved-diffusion}. 
In the flow matching evaluations, we use the pretrained 1-Rectified Flow model on CIFAR-10 released by \citet{liu2023flow}~\footnote{https://github.com/gnobitab/RectifiedFlow}.

\subsection{Datasets}
On every benchmark, we use $500$ ID and $500$ OOD test images from~\citet{shoushtari2026eigenscore}. The multi-timestep variant \texttt{CurlScore}$^\dagger$~(Oracle) reported in the main text additionally uses a validation set of 500 images per dataset (disjoint from the test set) to select the subset of timesteps used for aggregation.

\subsection{Evaluation Metric}
We use AUROC as the main evaluation metric, which is computed with the OOD set as the positive class. Let $S_{\mathrm{in}}$ and $S_{\mathrm{out}}$ denote the score values on the ID and the OOD images of a test pair. AUROC is the area under the receiver operating characteristic curve traced by sweeping a threshold across the score. It equals the probability that a randomly drawn OOD image is ranked above a randomly drawn ID image,
\begin{equation}
    \mathrm{AUROC}=\frac{1}{|S_{\mathrm{in}}|\,|S_{\mathrm{out}}|}\sum_{a\in S_{\mathrm{out}}}\ \sum_{b\in S_{\mathrm{in}}}\Big(\mathbf{1}[a>b]+\tfrac12\mathbf{1}[a=b]\Big),
\end{equation}
so it depends only on the ranking and not on any particular threshold. Higher AUROC indicates better performance, where an AUROC of $1.0$ represents a perfect classifier.

\begin{table*}[t]
\centering
\begin{tabular}{l l c c c}
\toprule
Benchmark & Backbone & $t$ & $n_d$ & $N$ \\
\midrule
CIFAR-10 / CIFAR-100 / SVHN as ID $^{\ast}$ & EDM  $32\times32$ & $75$ & $8$ & $5$ \\
CelebA as ID & EDM $32\times32$ & $250$ & $8$ & $5$ \\
ImageNet & iDDPM $64\times64$ & $25$ & $8$ & $5$ \\
Flow Matching (CIFAR-10 as ID) & 1-Rectified Flow & $0.8$ & $8$ & $5$ \\
\bottomrule
\end{tabular}
\caption{Configuration of \texttt{CurlScore} on each benchmark. The number of noise draws and power iterations is the same throughout. Only the noise level differs, because the three backbones use different noise schedules. $^{\ast}$ For CIFAR-100 vs.\ CelebA, we use $t=450$.}
\label{tab:config}
\end{table*}

\subsection{Score Configuration}
Our \texttt{CurlScore} is fully specified by three hyper-parameters: the noise level $t$ at which the score Jacobian is evaluated, the number of noise draws $n_d$, and the number of power iterations $N$. The specific configurations applied to each benchmark are detailed in Table~\ref{tab:config}.

\subsection{Multi-Timestep Aggregation}
To explore the ceiling of our method, we select a subset of timesteps for each test pair on an independent validation set and aggregate the score over that subset by its median, which yields the \texttt{CurlScore}$^{\dagger}$ results reported in the main paper. Table~\ref{tab:multistep_subsets} lists the selected subsets.

\begin{table}[h]
\centering

\begin{tabular}{l l l}
\toprule
ID & OOD & Selected timesteps \\
\midrule
CIFAR-10  & CIFAR-100 & $\{50,75,250,450\}$ \\
CIFAR-10  & SVHN      & $\{50\}$ \\
CIFAR-10  & CelebA    & $\{50,75,250,450\}$ \\
CIFAR-100 & CIFAR-10  & $\{50,100,250\}$ \\
CIFAR-100 & SVHN      & $\{50,75,350\}$ \\
CIFAR-100 & CelebA    & $\{350,450\}$ \\
SVHN      & CIFAR-10  & $\{75,100,350,450\}$ \\
SVHN      & CIFAR-100 & $\{75,100,350,450\}$ \\
SVHN      & CelebA    & $\{75,100,250,350,450\}$ \\
CelebA    & CIFAR-10  & $\{150,250,350,450\}$ \\
CelebA    & CIFAR-100 & $\{50,150,350,450\}$ \\
CelebA    & SVHN      & $\{150,250\}$ \\
\bottomrule
\end{tabular}
\caption{Timestep subsets selected on the validation split for \texttt{CurlScore}$^{\dagger}$.}
\label{tab:multistep_subsets}
\end{table}

\subsection{Estimator}
The power iteration in Algorithm 1 of the main text never requires $A_\theta$ itself, but only its action on a vector. We formulate this operation as:
\begin{equation}
    A_\theta v=\tfrac12\big(J_\theta v-J_\theta^{\top}v\big),
\end{equation}
where $J_\theta v$ is a Jacobian-vector product and $J_\theta^{\top}v$ a vector-Jacobian product, both obtained by automatic differentiation through the network. The Jacobian is therefore never explicitly assembled, and its $d\times d$ entries are never stored.

Two factors make the estimator computationally efficient. First, because $A_\theta$ is skew-symmetric, we have $A_\theta^\top u=-A_\theta u$. Thus, the cost of the transpose in each round does not exceed that of the forward process, and there is no need to implement a separate transpose operator. Second, we differentiate the denoiser rather than the score. The two Jacobians are related by $J_D=I+\sigma_t^2 J_s$, and the identity term is symmetric. Thus, it cancels out in the skew-symmetric part, yielding $\operatorname{skew}(J_D)=\sigma_t^2\operatorname{skew}(J_s)$. At a fixed noise level, $\sigma_t^2$ is a positive constant shared across all images. It scales each score proportionally without altering their ranking.

\subsection{Computational Hardware and Framework}
All experiments run on a single NVIDIA RTX 4090 with PyTorch 2.4 and CUDA 12.1, in the default floating-point precision of the framework.

\section{Baselines}
We compare our \texttt{CurlScore} against various OOD detectors for generative models. This section provides a brief overview of these baseline methods, enabling readers to quickly understand the background knowledge. Throughout, $\mathbf{x}$ denotes the test input and $p_\theta$ the density defined by the generative model. For diffusion models, $x_t=\mathbf{x}+\sigma_t\epsilon$ is the noised input and $s_\theta$ the learned score.

\noindent\textbf{NLL.} The most direct OOD score is the negative log-likelihood the model assigns to the input,
\begin{equation}
    \mathrm{NLL}(\mathbf{x})=-\log p_\theta(\mathbf{x}),
\end{equation}
which for diffusion models is evaluated through the probability-flow ODE. Inputs receiving a low likelihood are declared OOD input.

\noindent\textbf{DoS.} Density-of-states estimation~\cite{morningstar2021density} does not read a likelihood directly but asks how typical the model's own summary statistics are. Given $m$ statistics $T_1,\dots,T_m$ of the generative model, such as its log-likelihood, the log-probability of the latent code, and the log-determinant of its Jacobian, a kernel density estimate $\hat{q}_j$ is fitted to each statistic on the training set, and the score is
\begin{equation}
    \mathrm{DoS}(\mathbf{x})=\sum_{j=1}^{m}\log\hat{q}_j\big(T_j(\mathbf{x})\big),
\end{equation}
so that an input is flagged as OOD data when any of its statistics falls in a region rarely occupied by training data.

\noindent\textbf{WAIC.} Rather than a single model, WAIC~\cite{choi2018waic} uses an ensemble and penalises the disagreement among its members,
\begin{equation}
    \mathrm{WAIC}(\mathbf{x})=\mathbb{E}_\theta\!\left[\log p_\theta(\mathbf{x})\right]-\mathrm{Var}_\theta\!\left[\log p_\theta(\mathbf{x})\right],
\end{equation}
where the expectation and variance are taken over the ensemble. Inputs on which the ensemble disagrees are penalised even when their mean likelihood is high.

\noindent\textbf{TT.} The typicality test~\cite{nalisnick2019detecting} asks not whether the likelihood is low but whether it is \emph{atypical}, comparing it against the entropy of the model,
\begin{equation}
    \mathrm{TT}(\mathbf{x})=\Big|-\log p_\theta(\mathbf{x})-\hat{H}\Big|,
\end{equation}
where $\hat{H}$ estimates the entropy of the training distribution. Both unusually low and unusually high likelihoods are treated as OOD.

\noindent\textbf{IC.} Input complexity~\cite{serra2019input} corrects the likelihood by the description length of the input under a general-purpose lossless compressor,
\begin{equation}
    \mathrm{IC}(\mathbf{x})=-\log p_\theta(\mathbf{x})-L(\mathbf{x}),
\end{equation}
where $L(\mathbf{x})$ is the compressed length of $\mathbf{x}$. Subtracting $L$ removes the part of the likelihood that merely reflects how compressible the image is.

\noindent\textbf{DDPM-OOD.} DDPM-OOD~\cite{Graham_2023_CVPR} adds the noise to the input at each of $N$ levels along the diffusion trajectory and reconstructs it from every one of them. Each reconstruction is compared with the input under two metrics, mean squared error and LPIPS. And every comparison is standardised into a $z$-score against a validation set. The score is the average of all $2N$ standardised values,
\begin{equation}
    \mathrm{DDPM\text{-}OOD}(\mathbf{x})=\frac{1}{2N}\sum_{i=1}^{N}\ \sum_{m} z_m\big(d_m(\mathbf{x},\hat{\mathbf{x}}_i)\big),
\end{equation}
where $\hat{\mathbf{x}}_i$ is the reconstruction started from the $i$-th noise level and $z_m$ standardises metric $m$ by its validation statistics.

\noindent\textbf{LMD.} LMD~\cite{liu2023unsupervised} lifts the input off its manifold by masking it and maps it back by inpainting with the diffusion model. Half of the patches of an $N\times N$ checkerboard are masked, the mask is inverted between attempts so that every region is reconstructed at least once, and the perceptual distance between the input and each inpainting is measured. The score is the median over $r$ attempts,
\begin{equation}
    \mathrm{LMD}(\mathbf{x})=\operatorname*{median}_{i=1,\dots,r}\ \mathrm{LPIPS}\big(\mathbf{x},\hat{\mathbf{x}}_i\big),
\end{equation}
where $\hat{\mathbf{x}}_i$ is the inpainting of $\mathbf{x}$ under the $i$-th mask.

\noindent\textbf{DiffPath.} DiffPath~\cite{heng2024out} integrates the probability-flow ODE that carries the input to the standard normal and summarises the resulting path by its rate of change and its curvature,
\begin{equation}
    \sum_t\big\|\epsilon_\theta(x_t,t)\big\|_2^2,
    \qquad
    \sum_t\big\|\partial_t\epsilon_\theta(x_t,t)\big\|_2^2 ,
\end{equation}
where the time derivative is taken by finite differences along the trajectory. A density is then fitted to these statistics on training data and its likelihood is used as the score.

\noindent\textbf{DiffPathV2.} DiffPathV2~\cite{abdi2025zero} keeps the trajectory summary of DiffPath but reads the \emph{error} of the noise prediction instead of the prediction itself. Along the DDIM inversion path it forms the pixel-wise squared error $\mathrm{mse}(\mathbf{x},t)=\|\epsilon_\theta(x_t,t)-\epsilon(t)\|_2^2$, weights it by the inverted structural similarity between the input and the accumulated prediction, and pools it into six statistics,
\begin{equation}
    s_p=\sum_t\big\|\,\mathrm{mse}(\mathbf{x},t)\,\omega\,\big\|_p,
\end{equation}

\begin{equation}
    s_{p+3}=\sum_t\big\|\,\partial_t\,\mathrm{mse}(\mathbf{x},t)\,\omega\,\big\|_p,
\end{equation}
for $p=1,2,3$, where $\omega=\mathbf{1}-\mathrm{SSIM}\big(\mathbf{x},\sum_t\epsilon_\theta(x_t,t)\big)$. The first three terms measure the size of the prediction error and the last three its rate of change along the path. A Gaussian mixture is fitted to the six statistics on an ID validation set and its likelihood is the score.

\noindent\textbf{SCOPED.} SCOPED~\cite{barkley2026scoped} compares the magnitude of the score with the local curvature of the log-density, two quantities whose expectations coincide on the typical set. Writing $s=-\nabla_x\log p$ and $\kappa=\operatorname{Tr}(\nabla_x s)$, the test statistic is their ratio,
\begin{equation}
    T(\mathbf{x})=\frac{\|s(\mathbf{x})\|_2^2}{\kappa(\mathbf{x})},
\end{equation}
which stays close to one for typical inputs. Since the value of $T$ is not comparable across models, the final score fits a kernel density estimate $h$ to the values of $T$ on ID data and uses $-\log h(T(\mathbf{x}))$. 

\noindent\textbf{GEPC.} GEPC~\cite{rouzoumka2026gepc} measures the energy of the equivariance residual, normalised by the score norm,
\begin{equation}
    \mathrm{GEPC}(\mathbf{x})=\frac{1}{|G|}\sum_{g\in G}
    \frac{\big\|P_g^{-1}s_\theta(P_g x_t,t)-s_\theta(x_t,t)\big\|_2^2}
         {\big\|s_\theta(x_t,t)\big\|_2^2},
\end{equation}
where $P_g$ is the action of $g$ on the image.

\noindent\textbf{EigenScore.} EigenScore~\cite{shoushtari2026eigenscore} reads the covariance of the denoising posterior $p(\mathbf{x}_0\mid x_t)$, which by Tweedie's identity is
\begin{equation}
    \Sigma_t(x_t)=\sigma_t^2\big(I+\sigma_t^2\nabla_x^2\log p_t(x_t)\big),
\end{equation}
and takes the sum of its $K$ largest eigenvalues as the score,
\begin{equation}
    \mathrm{EigenScore}(\mathbf{x})=\sum_{k=1}^{K}\lambda_k\big(\Sigma_t(x_t)\big).
\end{equation}
A distribution shift is expected to inflate the leading directions of this covariance, so a larger value indicates OOD. 

\begin{figure*}[tbp]
    \centering
\begin{lstlisting}[language=Python]
def curl_score(x0, t, net, n_draws=8, n_iters=5):
    score = 0.
    for _ in range(n_draws):
        xt = x0 + sigma(t) * torch.randn_like(x0)
        v = unit(torch.randn_like(x0))
        for _ in range(n_iters):
            w = A_apply(net, xt, t, v)      # w = A v
            sigma1 = w.norm()
            v = unit(-A_apply(net, xt, t, w))   # A^T w = -A w
        score += sigma1 / n_draws
    return score                            # higher = more OOD

def A_apply(net, xt, t, v):
    """A v = 0.5 * (J v - J^T v), J = Jacobian of the denoiser."""
    # J^T v : one vector-Jacobian product
    x = xt.detach().requires_grad_(True)
    Jt_v = torch.autograd.grad(net(x, t), x, grad_outputs=v)[0]
    # J v : Jacobian-vector product via double backward
    x = xt.detach().requires_grad_(True)
    out = net(x, t)
    u = torch.zeros_like(out, requires_grad=True)
    Jt_u = torch.autograd.grad(out, x, u, create_graph=True)[0]
    J_v = torch.autograd.grad(Jt_u, u, grad_outputs=v)[0]
    return 0.5 * (J_v - Jt_v)
\end{lstlisting}
    \caption{PyTorch-like code of our \texttt{CurlScore} implementation.}
    \label{fig:pseudo-code}
\end{figure*}

\section{Pseudo Code of \texttt{CurlScore}}
Fig.~\ref{fig:pseudo-code} presents the PyTorch-like implementation of our \texttt{CurlScore}. The Jacobian is never assembled: both products are obtained from the denoiser by automatic differentiation, and the skew-symmetry of $A_\theta$ lets the transpose in each pass reuse the same routine with a sign flip.

\section{Additional Experimental Results}
\subsection{Stability across Seeds}
The estimator contains two sources of randomness: the noise draws $\epsilon$ and the initial vector of the power iteration. Thus, we recompute the entire main table under production settings using five random seeds. The seeds are disjoint from the one used for the reported numbers, so this is an independent check rather than an average inclusive of the original run. As can be seen in Table~\ref{tab:multiseed}, the average AUROC is $0.885\pm0.003$ across all test pairs, which is consistent with the reported $0.884$. And no single test pair has a standard deviation exceeding $0.007$.

\begin{table}[h]
\centering
\begin{tabular}{l l c}
\toprule
ID & OOD & AUROC \\
\midrule
CIFAR-10  & CIFAR-100 & $0.867\pm0.004$ \\
CIFAR-10  & SVHN      & $0.917\pm0.003$ \\
CIFAR-10  & CelebA    & $0.880\pm0.005$ \\
CIFAR-100 & CIFAR-10  & $0.683\pm0.003$ \\
CIFAR-100 & SVHN      & $0.788\pm0.003$ \\
CIFAR-100 & CelebA    & $0.697\pm0.007$ \\
SVHN      & CIFAR-10  & $0.966\pm0.004$ \\
SVHN      & CIFAR-100 & $0.952\pm0.002$ \\
SVHN      & CelebA    & $0.959\pm0.003$ \\
CelebA    & CIFAR-10  & $0.974\pm0.002$ \\
CelebA    & CIFAR-100 & $0.953\pm0.001$ \\
CelebA    & SVHN      & $0.986\pm0.002$ \\
\midrule
\multicolumn{2}{l}{\textbf{Average}} & $\mathbf{0.885\pm0.003}$ \\
\bottomrule
\end{tabular}
\caption{OOD detection results (AUROC~$\uparrow$) of \texttt{CurlScore} over $5$ random seeds at the production setting of Table~\ref{tab:config} ($N=5$, $n_d=8$), reported as mean $\pm$ sample standard deviation.}
\label{tab:multiseed}
\end{table}

\subsection{Sensitivity to the Noise Level}
\begin{figure}[t]
    \centering
    \includegraphics[width=0.98\linewidth]{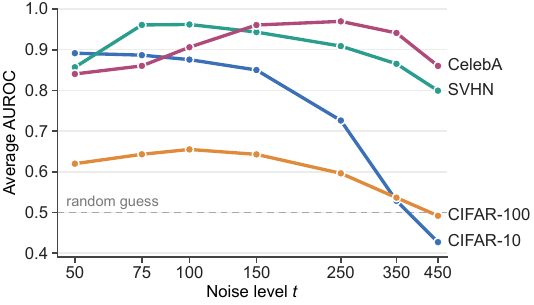}
    \caption{OOD detection results (AUROC~$\uparrow$) of \texttt{CurlScore} across noise levels $t$ from $50$ to $450$.}
    \label{fig:t_sensitivity}
\end{figure}

Fig.~\ref{fig:t_sensitivity} presents the AUROC of \texttt{CurlScore} across different noise levels. As can be seen, the optimal choice of $t$ depends on the ID model: CIFAR-10, CIFAR-100, and SVHN achieve the best performance at smaller noise levels ($t \le 100$), whereas CelebA peaks at a larger noise level ($t = 250$), in line with the configuration in Table~\ref{tab:config}.

\subsection{Statistical Significance of the Improvement over EigenScore}
We evaluate the statistical significance of the improvement of \texttt{CurlScore} over EigenScore across the $14$ ID-OOD pairs reported in the Table~1 and 2 in the main text. Because the comparisons reported in the main text are stated in terms of the average AUROC, we test the mean of pairwise differences to align the tested quantity with the claimed one. Under the null hypothesis that both scores are equally accurate, the sign of each pairwise difference is exchangeable. Therefore, we enumerate all $2^{14}=16{,}384$ sign assignments to obtain the exact two-sided permutation distribution of the mean difference, which requires no distributional assumptions. As shown in Table~\ref{tab:significance}, our \texttt{CurlScore} attains the higher AUROC on $10$ of the $14$ pairs, and the mean difference of $+0.071$ over the $14$ pairs is significant at the $0.05$ level with an exact two-sided $p$-value of $0.024$.

Applying the Wilcoxon signed-rank test on the same $14$ differences yields $p=0.068$. This discrepancy arises because the rank test discards the magnitude of each difference. Three of the four pairs where EigenScore leads use SVHN as the ID dataset, where its AUROC already reaches at least $0.982$, and our deficit never exceeds $0.033$. In contrast, our largest gains reach $+0.353$ on the ImageNet vs. SVHN and $+0.270$ on CIFAR-100 vs. CelebA, where the AUROC of EigenScore drops to $0.616$ and $0.427$. These gains are more than $8$ times larger than any of our deficits. However, the rank test treats these near-tie results on par with our most substantial gains. 

Both tests point in the same direction, and together they quantify the pattern discussed in the Limitations and Discussion section: our largest gains occur on test pairs that existing methods fail to separate.

\begin{table}[t]
    \centering
    \begin{tabular}{l c c}
    \toprule
    Test & Statistic & $p$ \\
    \midrule
    Permutation on $\bar{d}$ & $\bar{d}=+0.071$ & $0.024$ \\
    Wilcoxon signed-rank     & $W_{+}=82$       & $0.068$ \\
    \bottomrule
    \end{tabular}
    \caption{Statistical tests of the difference between \texttt{CurlScore} and EigenScore over the 14 ID-OOD pairs from Table~1 and Table~2 in the main text. Both $p$-values are exact and two-sided, obtained by enumerating all $2^{14}$ sign assignments of the per-pair differences. A positive $\bar{d}$ favours \texttt{CurlScore}.}
    \label{tab:significance}
\end{table}

\subsection{Complementarity with EigenScore}
\texttt{CurlScore} and EigenScore~\cite{shoushtari2026eigenscore} capture distinct OOD signals: within each dataset, the Spearman correlation between the two scores ranges only from $0.50$ to $0.74$. Specifically, EigenScore relies more heavily on image complexity (measured by compressed PNG size). Consequently, \texttt{CurlScore} is more suitable when OOD inputs are simpler than ID data, such as when SVHN serves as the OOD dataset.

\section{Additional Limitations}
\texttt{CurlScore} is not applicable to energy-parameterized networks~\cite{du2023reduce}, as their curl is identically zero. However, mainstream diffusion and flow-matching models do not adopt this parameterization. In addition, near-OOD detection remains an open and challenging problem. 

\begin{figure}[t]
    \centering
    \includegraphics[width=0.98\linewidth]{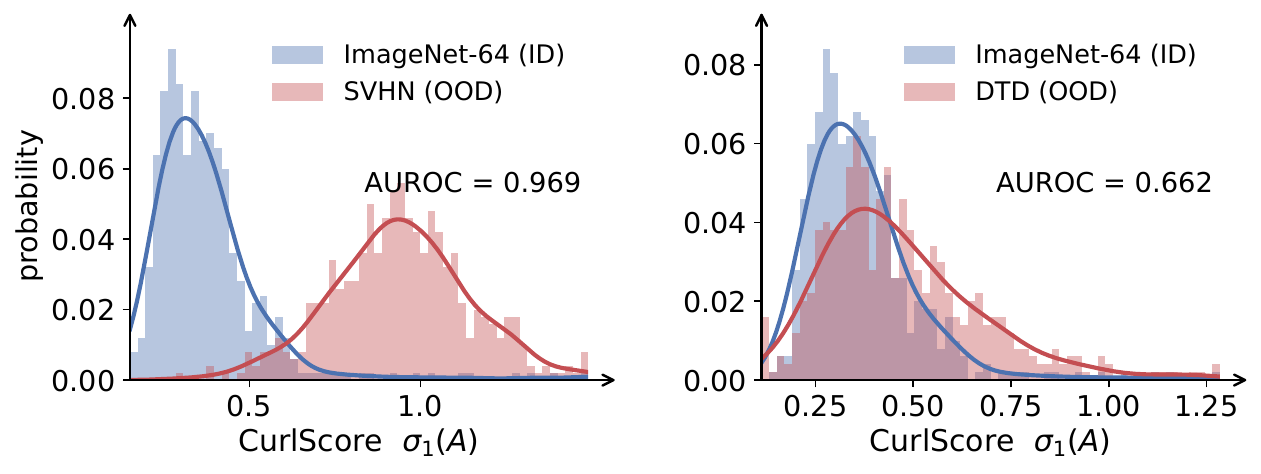}
    \caption{Score distributions of \texttt{CurlScore} on the ImageNet benchmark.}
    \label{fig:distribution_imagenet}
\end{figure}

\section{Additional Visualizations}
\subsection{Score distributions of Standard Benchmark} 
\begin{figure*}[t]
    \centering
    \includegraphics[width=0.95\linewidth]{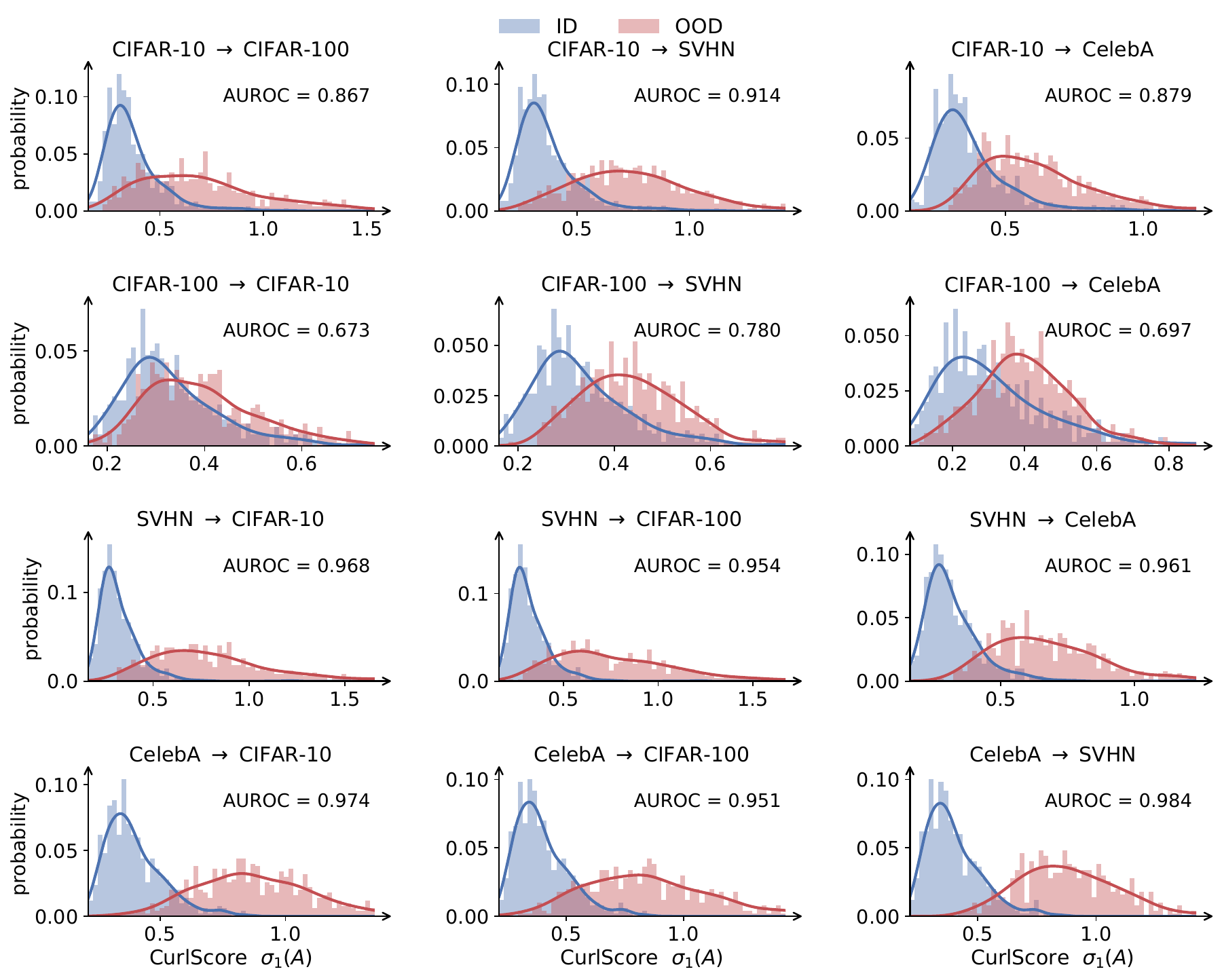}
    \caption{Score distributions of \texttt{CurlScore} on the standard benchmark.}
    \label{fig:distribution_cifar}
\end{figure*}

Fig.~\ref{fig:distribution_cifar} depicts the score distributions of our \texttt{CurlScore} on the standard benchmark. As can be seen, our method achieves the clear separation between ID and OOD data across all test pairs.

\subsection{Score distributions of ImageNet Benchmark} 
Fig.~\ref{fig:distribution_imagenet} depicts the score distributions of our \texttt{CurlScore} on the ImageNet benchmark. As can be seen, our \texttt{CurlScore} scales effectively to the large-scale ImageNet benchmark.

\subsection{Score distributions on 1-Rectified Flow} 
\begin{figure*}[t]
    \centering
    \includegraphics[width=0.95\linewidth]{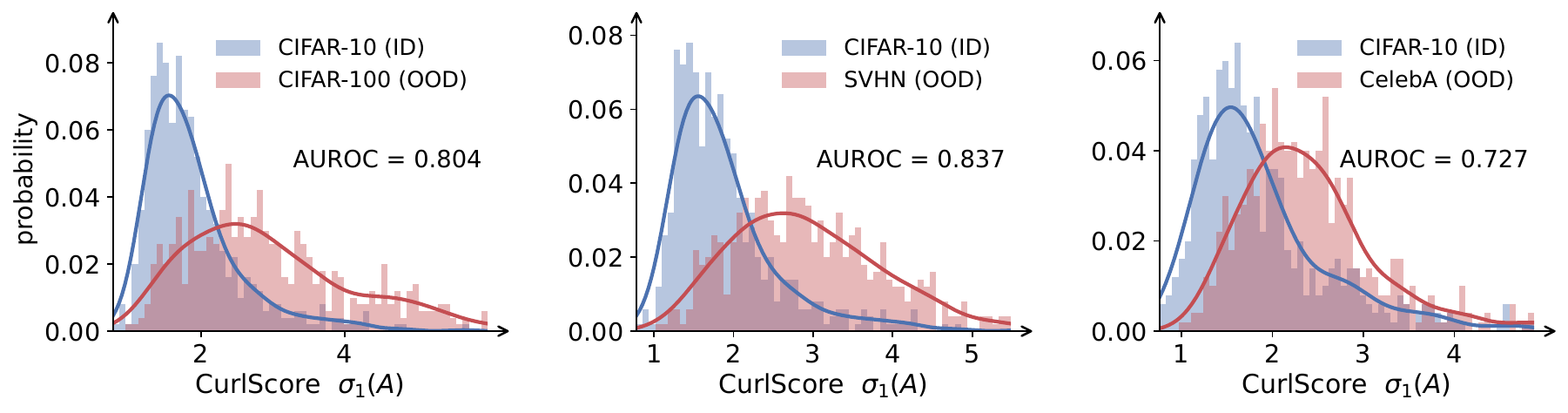}
    \caption{Score distributions of \texttt{CurlScore} on 1-Rectified Flow.}
    \label{fig:distribution_flow}
\end{figure*}

Fig.~\ref{fig:distribution_flow} depicts the score distributions of our \texttt{CurlScore} on 1-Rectified Flow. As can be seen, our \texttt{CurlScore} is also applicable to flow matching models.

\raggedbottom


\end{document}